\documentclass[11pt]{article}
\usepackage{arxiv}
\usepackage[T1]{fontenc}
\usepackage[numbers,sort&compress]{natbib}
\usepackage{amsmath,amssymb,graphicx,booktabs,tabularx,array,multirow,siunitx}
\usepackage{xcolor,xurl}
\usepackage[hidelinks]{hyperref}
\renewcommand{\shorttitle}{PV-JEPA for Probabilistic Photovoltaic Power Forecasting}
\title{PV-JEPA: Multimodal Predictive Representation Learning for Probabilistic Ultra-Short-Term Photovoltaic Power Forecasting}
\author{Liang Pan\textsuperscript{1}\qquad Xixi Sun\textsuperscript{1,2}\thanks{Co-first author and corresponding author. Email: \href{mailto:xixi.sun@hdu.edu.cn}{xixi.sun@hdu.edu.cn}, \href{mailto:sunxixi95@gmail.com}{sunxixi95@gmail.com}.}\qquad Yuyu Yin\textsuperscript{1,2}\\[5pt]
\normalfont\small\textsuperscript{1}School of Computer Science, Hangzhou Dianzi University, Hangzhou, China\\
\normalfont\small\textsuperscript{2}Key Laboratory of Complex Systems Modeling and Simulation\\
\normalfont\small Ministry of Education, Hangzhou, China}
\date{}
\begin{document}
\maketitle
\begin{abstract}
Rapid fluctuations in photovoltaic (PV) power complicate grid dispatch, making accurate ultra-short-term forecasts important for safe grid operation.
Generative forecasting methods model cloud evolution by synthesizing future sky images, but pixel-level reconstruction adds computational cost.
We propose PV-JEPA, a multimodal joint-embedding predictive architecture for PV power forecasting.
During self-supervised pretraining, the Cross-modal Masking Mixture (CoMIX) creates different patterns of missing inputs.
Independent encoders extract image and power representations. Horizon-queried Cross-modal Aggregation (HoCA) uses learnable position queries and parallel cross-attention to retrieve and adaptively fuse information from both modalities.
The representation predictor then infers latent representations at masked positions from the fused context.
During supervised fine-tuning, the model receives only historical sky images and power sequences, while future positions are masked.
The encoders and HoCA remain frozen, and only the representation predictor and the multi-quantile head are fine-tuned.
The pretrained inference process is thereby adapted to predict future representations.
The multi-quantile head maps future representations to conditional quantiles of PV power to produce point forecasts and prediction intervals.
On the SKIPP'D test split, PV-JEPA achieved a pooled $R^2$ of $0.8927$ across eight forecast steps and a skill score of $0.2833$ relative to persistence.
Its pooled RMSE was lower than that of the compared full-supervision baselines.
PV-JEPA provides a reusable representation learning framework for ultra-short-term PV power and uncertainty forecasting without the need to synthesize future sky images.
\end{abstract}

\keywords{Ultra-short-term \textperiodcentered{} photovoltaic power forecasting \textperiodcentered{} Multimodal learning \textperiodcentered{} Predictive representation learning \textperiodcentered{} Probabilistic forecasting}

\section{Introduction}
\label{sec:introduction}

As photovoltaic (PV) generation accounts for a growing share of power supply, accurate ultra-short-term forecasts are increasingly important for safe and economical grid operation \citep{nie2024skygpt}.
Rapid changes in cloud cover can cause PV output to rise or fall within minutes, complicating real-time supply--demand balancing and increasing demands on reserve allocation, energy storage control, and generator ramp management \citep{wen2021ramp,nouri2024ramprate}.
Forecasting these changes provides time to adjust dispatch and control before fluctuations occur.
Recent sky images provide timely information about cloud motion and solar occlusion, revealing visual cues before their effects appear in power measurements \citep{nie2024skygpt}.

Existing data-driven approaches include historical time-series modeling, sky image analysis, and multimodal fusion.
Methods based on historical power and weather sequences use time-series models to characterize the system state and its evolution. Recurrent neural networks (RNNs) and Transformers are often used to learn temporal dependencies \citep{ajith2023survey}.
To capture trends, periodicity, and local structure in sequences, DLinear decomposes a sequence and forecasts its trend and seasonal components separately.
PatchTST uses channel independence and sequence patching, whereas TimesNet rearranges sequences into two-dimensional structures according to different periods and uses convolutions to extract intra-period and inter-period variations \citep{zeng2023dlinear,nie2023patchtst,wu2023timesnet}.
More recently, pretrained large language models (LLMs) have also been applied to time-series forecasting.
Gao et al. combine historical scenario retrieval with alignment between numerical and linguistic semantics, enabling pretrained representations to support distributed PV power estimation \citep{gao2026pretrained}.

Sky-image forecasting research has progressed from optical-flow motion estimation to deep spatiotemporal feature learning, with an emphasis on cloud position, shape, and evolution \citep{chow2015cloudmotion,feng2022cnn,liu2023spatiotemporal}.
Vision Transformers (ViTs) use attention to model spatial relationships in sky images \citep{xu2023vit}; video extensions also capture changes across frames.
The Multi-Stream Video Vision Transformer (MS-ViViT) extracts different spatiotemporal features from consecutive sky images for subsequent power forecasting \citep{rastgoo2025reformer}.

Power sequences record the actual response of a PV plant, while sky images provide the spatial dynamics of surrounding clouds.
Combining them can provide complementary information unavailable from either input alone.
Multimodal research has progressed from feature concatenation toward temporal alignment, selective interaction, and adaptive fusion \citep{zhang2023multimodal,zhang2026skybimamba}.
Sky-BiMamba combines temporal alignment and gating to adjust the contributions of the two streams \citep{zhang2026skybimamba}.
Visual prompting methods use numerical sequences to query image features while accounting for the temporal validity of visual cues \citep{liu2026pavpnet}.
Physical priors and cross-modal alignment have also been used to guide feature extraction and strengthen relationships between inputs \citep{fang2026physics}.
These advances have improved the accuracy and adaptability of multimodal PV forecasting across different scenarios, yet models are generally designed and trained for specific targets.
Even when the available input data and modeling pipeline are similar, changing the downstream task from power regression to event prediction, such as ramp risk, often requires renewed supervised training and may also require architectural changes.

Another approach forecasts PV power from generated future sky images, explicitly modeling cloud evolution as an intermediate step.
Early methods used convolutional recurrent networks such as ConvLSTM to extrapolate spatiotemporal changes in image sequences \citep{shi2015convlstm}.
PhyDNet subsequently introduced physical dynamics constraints into video prediction \citep{leguen2020phydnet}.
SkyGPT combines VideoGPT's stochastic generation capability with physical dynamics constraints to generate multiple possible future sky sequences. These sequences are mapped to power forecasts, linking uncertainty in cloud evolution to probabilistic power forecasting \citep{nie2024skygpt}.
Diffusion models have subsequently been used to generate future sky images, which are combined with historical power and a multimodal Transformer for probabilistic forecasting \citep{xiong2025multimodal}.
PV-MM-Diffusion incorporates joint image and power generation into an end-to-end diffusion framework \citep{huang2026diffusion}.
These methods use future images as learning targets or intermediate prediction results and require image decoding and pixel reconstruction.

\begin{figure}[!htbp]
  \centering
  \includegraphics[width=\linewidth]{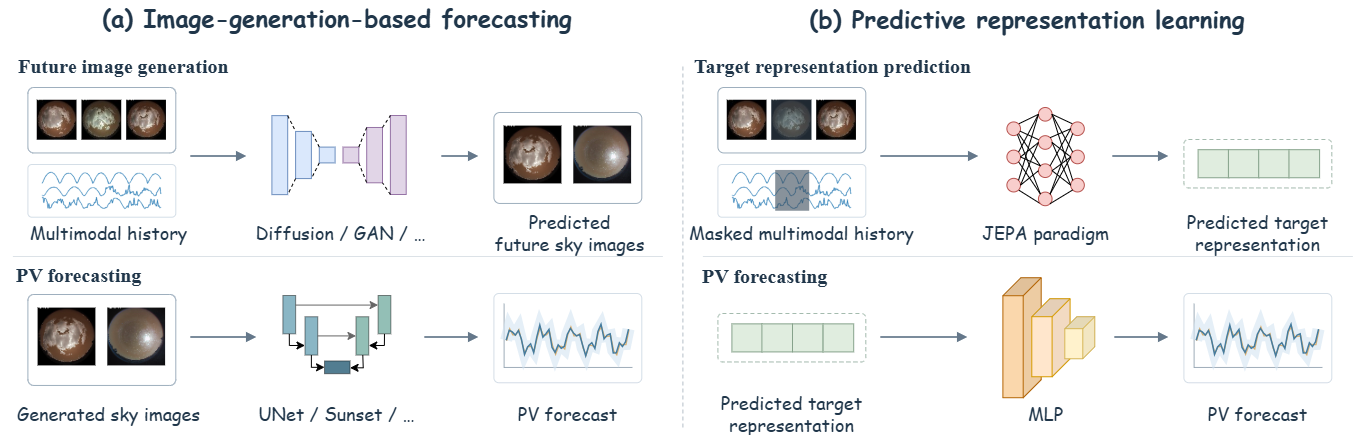}
  \caption{Future image synthesis and latent representation prediction.}
  \label{fig:motivation}
\end{figure}

Predicting future sky conditions from historical image sequences shares a goal with world models, which learn how an environment evolves from past observations to predict its future states \citep{ha2018worldmodels}.
Generative approaches such as Sora explore world simulation through video synthesis \citep{sora2024video}, whereas the joint-embedding predictive architecture (JEPA) represents a non-generative approach that directly predicts representations \citep{lecun2022jepa,assran2023ijepa}.
Its video extension, V-JEPA, predicts embeddings of masked video regions from visible context. A target branch provides the learning signal, eliminating the need to reconstruct image pixels (Fig.~\ref{fig:motivation}) \citep{bardes2024vjepa}.

To address the cost of future image reconstruction and the task-specific design of supervised forecasting models, we propose PV-JEPA, a two-stage multimodal framework.
PV-JEPA first learns reusable representations and then adapts them for power forecasting.
During pretraining, the Cross-modal Masking Mixture (CoMIX) constructs paired masked inputs. Two encoders and Horizon-queried Cross-modal Aggregation (HoCA) extract and aggregate image and power information.
The representation predictor then infers representations at missing positions.
During downstream fine-tuning, future positions are masked and the encoders and HoCA are frozen.
Only the representation predictor and the multi-quantile head are fine-tuned. The head maps predicted future representations to power quantiles, yielding point forecasts and prediction intervals.
The backbone also provides a basis for replacing the prediction head to support probabilistic forecasting of events such as ramps or low power output.
This study focuses on future power forecasting as the main task and compares it directly with existing methods.

The main contributions are as follows.
\begin{enumerate}
  \item \textbf{A JEPA pretraining framework for ultra-short-term PV forecasting.}
        The framework learns to predict representations at masked positions from visible context during pretraining, guided by targets from a slowly updated branch.
        For downstream forecasting, this predictive capability is adapted to future positions, and a multi-quantile head maps their representations to power forecasts without synthesizing future sky images.
  \item \textbf{The Cross-modal Masking Mixture (CoMIX).}
        CoMIX combines diverse temporal and cross-modal masking patterns to mitigate local interpolation shortcuts.
        By limiting single-modality shortcuts, these tasks encourage the model to combine available sky image and power information when predicting missing representations.
  \item \textbf{Horizon-queried Cross-modal Aggregation (HoCA).}
        Position queries read sky image and power representations in parallel, and feature-wise gating adjusts the weights of the two streams.
        This builds a joint representation for each prediction position, connecting multimodal encoding with future representation prediction.
  \item \begin{minipage}[t]{\linewidth}
        \textbf{Efficient representation reuse for downstream power forecasting.}
        The same pretrained backbone can be paired with deterministic or probabilistic power forecasting heads.
        Freezing the backbone allows downstream adaptation by training a small prediction head, reducing the number of updated parameters and the cost of training.
  \end{minipage}
\end{enumerate}

The remainder of this paper is organized as follows.
Section~\ref{sec:method} introduces the two-stage framework and training objectives.
Section~\ref{sec:setup} describes the dataset, metrics, baselines, and implementation details.
Section~\ref{sec:results} reports and discusses the experimental results, and Section~\ref{sec:conclusion} concludes the paper.

\section{Methodology}
\label{sec:method}

This section presents the network architecture and two-stage learning process of PV-JEPA.
Section~\ref{sec:framework} defines the forecasting task and overall framework. Sections~\ref{sec:encoders} and \ref{sec:fusion} describe the two encoders and Horizon-queried Cross-modal Aggregation (HoCA), Sections~\ref{sec:pretrain} and \ref{sec:masking} explain self-supervised pretraining and the CoMIX masking strategy, and Section~\ref{sec:finetune} presents supervised fine-tuning.

\subsection{Forecasting task and two-stage framework}
\label{sec:framework}
\label{sec:task}

Given $T$ historical observations, we seek to predict the next $H$ steps of photovoltaic power from paired sky images and power measurements.
The historical sky images are denoted by $I_{t-T+1:t}\in\mathbb R^{T\times C\times H_I\times W_I}$, where $C$, $H_I$, and $W_I$ specify the image channels, height, and width.
The aligned power measurements are denoted by $P_{t-T+1:t}\in\mathbb R^{T\times 1}$, with $t$ indicating the current time.
For the future sequence $P_{t+1:t+H}\in\mathbb R^{H\times 1}$, probabilistic forecasting estimates conditional quantiles $\widehat P_{t+1:t+H}^{(\mathcal A)}\in\mathbb R^{H\times K}$ at $K$ ordered levels $\mathcal A=\{\alpha_1,\ldots,\alpha_K\}\subset(0,1)$.

\begin{figure}[!htbp]
  \centering
  \includegraphics[width=0.94\linewidth]{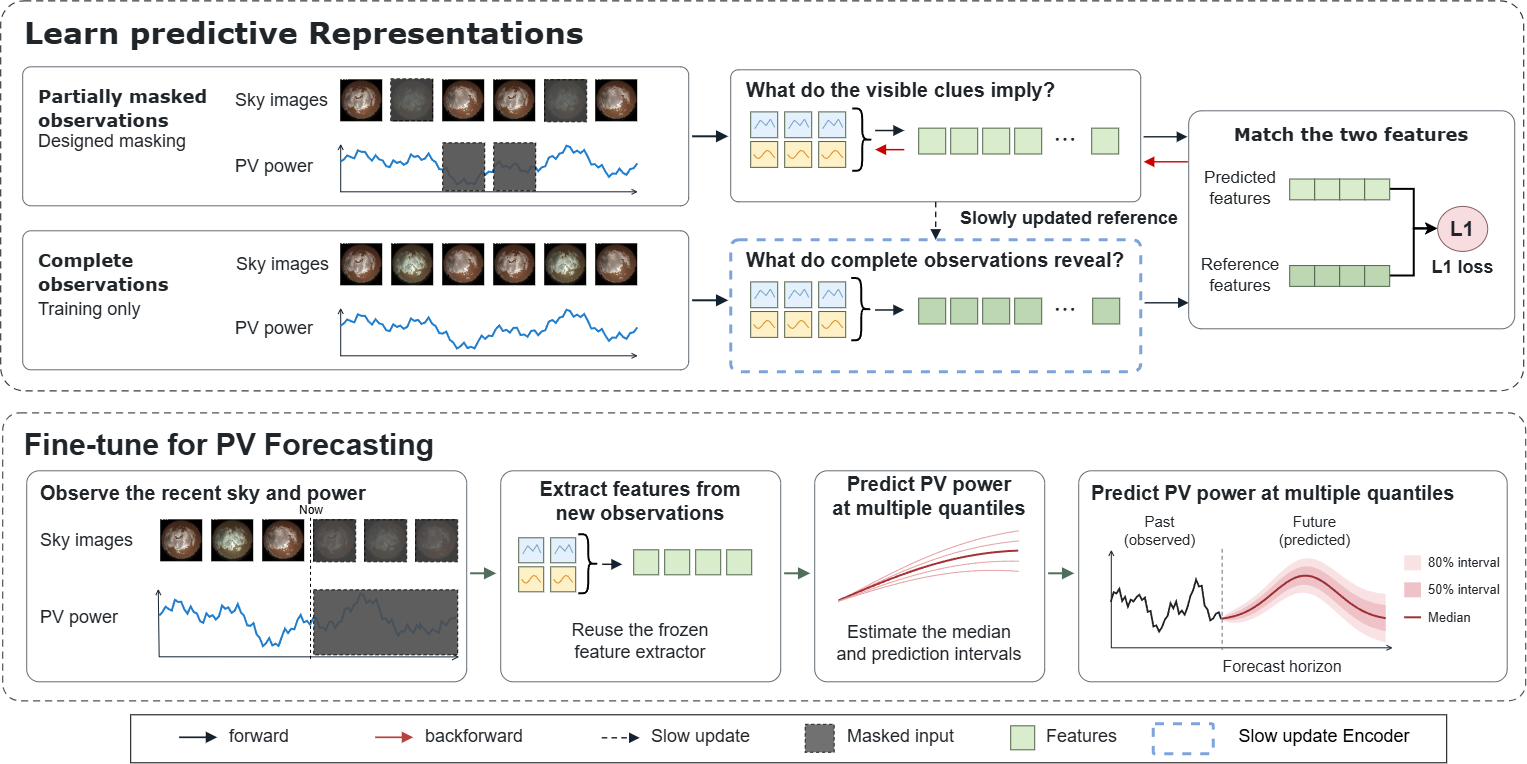}
  \caption{Two-stage learning process of PV-JEPA. Top: predicted and reference representations are matched at masked positions. Bottom: the frozen feature extractor is reused to learn quantile forecasts of future power.}
  \label{fig:framework}
\end{figure}

PV-JEPA addresses this task through representation pretraining followed by supervised fine-tuning (Fig.~\ref{fig:framework}).
Pretraining uses complete windows of length $L=T+H$, with image and power inputs in $\mathbb R^{L\times C\times H_I\times W_I}$ and $\mathbb R^{L\times 1}$, respectively.
CoMIX selects positions $\mathcal M_I,\mathcal M_P\subseteq\{1,\ldots,L\}$ to mask in each modality, and the model predicts latent representations from the remaining context:
\begin{equation}
  \widehat Z=\mathcal F_{\mathrm{pre}}\!\left(
    I_{t-T+1:t+H},P_{t-T+1:t+H},\mathcal M_I,\mathcal M_P;
    \theta,\phi\right).
  \label{eq:pretrain-mapping}
\end{equation}
Here, $\theta$ denotes the parameters of the encoders and HoCA.
The representation predictor is parameterized by $\phi$.
Its output $\widehat Z\in\mathbb R^{L\times d_{\mathrm{model}}}$ assigns a $d_{\mathrm{model}}$-dimensional representation to each window position.

For downstream forecasting, the image and power inputs have shapes $\mathbb R^{T\times C\times H_I\times W_I}$ and $\mathbb R^{T\times 1}$, respectively.
All future positions are masked, so that only historical observations provide context.
The encoders and HoCA are frozen, while the predictor and a multi-quantile head are fine-tuned to map future representations to power quantiles:
\begin{equation}
  \begin{aligned}
    \widehat P_{t+1:t+H}^{(\mathcal A)}
    &=\mathcal F_{\mathrm{PV}}\!\left(
      I_{t-T+1:t},P_{t-T+1:t};\theta_{\mathrm{pre}},\phi,\psi\right)\\
    &=r_\psi\!\left(
      \left[\mathcal F_{\mathrm{pre}}\!\left(
        I_{t-T+1:t},P_{t-T+1:t},
        \mathcal M_{\mathrm{fut}},\mathcal M_{\mathrm{fut}};
        \theta_{\mathrm{pre}},\phi\right)\right]_{\mathrm{fut}}
      \right).
  \end{aligned}
  \label{eq:downstream-mapping}
\end{equation}
Here, $\theta_{\mathrm{pre}}$ denotes the pretrained encoder and HoCA parameters, which remain frozen during fine-tuning.
The mask set $\mathcal M_{\mathrm{fut}}=\{T+1,\ldots,T+H\}$ specifies that all future positions are masked.
The operator $[\cdot]_{\mathrm{fut}}$ extracts the predicted representations at the final $H$ positions, yielding a matrix in $\mathbb R^{H\times d_{\mathrm{model}}}$.
The predictor parameters $\phi$ are initialized from pretraining and updated jointly with the head parameters $\psi$.

\subsection{Multimodal spatiotemporal encoding}
\label{sec:encoders}
\label{sec:enc-encoder}

\begin{figure}[!htbp]
  \centering
  \includegraphics[width=\linewidth]{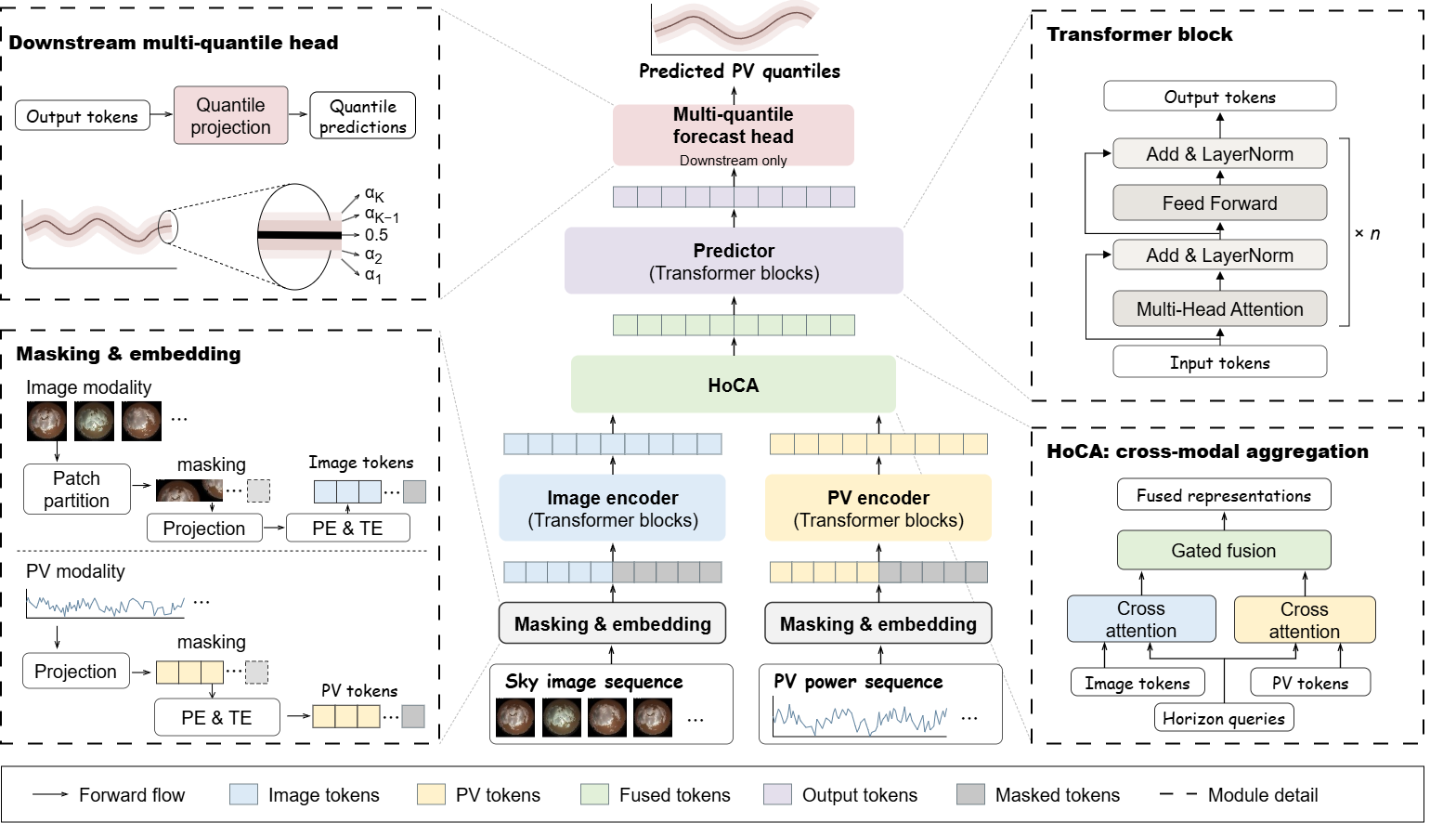}
  \caption{Network architecture of PV-JEPA. HoCA aggregates image and power information, and the prediction head maps future representations to power quantiles. PE and TE denote positional and temporal encodings.}
  \label{fig:inference-modules}
\end{figure}

Sky images capture the spatial distribution and evolution of clouds, while power sequences record past changes in photovoltaic output.
PV-JEPA encodes the two modalities in independent branches to obtain image and power representations for each time step.
Each token feature is represented as a row vector.
Figure~\ref{fig:inference-modules} shows the network architecture from the downstream forecasting perspective.

\subsubsection{Spatiotemporal encoding of sky images}
\label{sec:image-encoding}

Cloud motion and transitions in cloud morphology provide visual cues about subsequent solar occlusion and power changes.
The image branch first maps the sky image sequence $I$ to patch tokens:
\begin{equation}
  E_I=\operatorname{PatchEmbed}(I).
  \label{eq:img-embed}
\end{equation}
The layer applies the same two-dimensional convolution to each frame to project its non-overlapping patches into $d_{\mathrm{model}}$ dimensions.
The resulting spatial grid is flattened into $N_p$ tokens per frame, yielding $E_I\in\mathbb R^{L\times N_p\times d_{\mathrm{model}}}$ in temporal order.

Embeddings of masked frames are then replaced as follows:
\begin{equation}
  \widetilde E_I=\operatorname{Mask}\!\left(E_I;\mathcal M_I,\mathbf m_I\right).
  \label{eq:mask}
\end{equation}
For each frame indexed by $\mathcal M_I$, the $\operatorname{Mask}()$ operation replaces every patch embedding with the same learnable vector $\mathbf m_I\in\mathbb R^{d_{\mathrm{model}}}$; embeddings at unmasked positions remain unchanged.
Zeroing frames before patch embedding can lead to similar patch embeddings determined by the shared projection.
Replacing them after projection instead gives the model a learnable representation of missing input independent of that projection.
The sampling tasks are described in Section~\ref{sec:masking}.

Spatial and temporal positional encodings are added after replacement to provide the model with information about patch locations and frame order:
\begin{equation}
  U_I=\widetilde E_I+\Pi^{\mathrm{space}}+\Pi^{\mathrm{time}}.
  \label{eq:img-position}
\end{equation}
Here, $\Pi^{\mathrm{space}}\in\mathbb R^{N_p\times d_{\mathrm{model}}}$ is a learnable spatial positional encoding, and $\Pi^{\mathrm{time}}\in\mathbb R^{L\times d_{\mathrm{model}}}$ is a fixed sinusoidal temporal encoding, broadcast along the temporal and patch dimensions, respectively.

The frame-wise token matrices are concatenated in temporal order, combining the temporal and patch dimensions of $U_I$ into the Transformer input $V^{(0)}\in\mathbb R^{LN_p\times d_{\mathrm{model}}}$.
An $n_I$-layer vision Transformer~\citep{dosovitskiy2021vit} maps the input tokens to a sequence of spatiotemporal representations:
\begin{equation}
  V^{(n_I)}=\operatorname{Transformer}_I\!\left(V^{(0)}\right).
  \label{eq:img-transformer}
\end{equation}
Each layer uses multi-head self-attention and a feed-forward network (FFN), each followed by a residual connection and layer normalization (LN).
Self-attention allows the tokens to exchange information across image patches and time steps, capturing spatial and temporal dependencies in the sky image sequence.

Finally, the output tokens are layer-normalized and mean-pooled over the patches within each frame:
\begin{equation}
  Z_I=\operatorname{Pool}_{\mathrm{mean}}\!\left(
    \operatorname{LN}\!\left(V^{(n_I)}\right)\right).
  \label{eq:img-pool}
\end{equation}
Mean pooling averages the $N_p$ patch tokens of each frame into a single vector.
This yields a sequence of latent image representations $Z_I\in\mathbb R^{L\times d_{\mathrm{model}}}$, with one vector per time step.

\subsubsection{Temporal encoding of photovoltaic power}
\label{sec:power-encoding}

Historical power sequences reflect recent changes in photovoltaic output.
The power branch first projects the power sequence $P\in\mathbb R^{L\times1}$ into an embedding space through a shared linear layer:
\begin{equation}
  E_P=\operatorname{Linear}(P).
  \label{eq:pv-embed}
\end{equation}
The resulting power embeddings are denoted by $E_P\in\mathbb R^{L\times d_{\mathrm{model}}}$.

The power branch applies the mask replacement operation in Eq.~\eqref{eq:mask} and adds positional encoding:
\begin{equation}
  V_P^{(0)}=\operatorname{Mask}\!\left(E_P;\mathcal M_P,\mathbf m_P\right)+\Pi_P.
  \label{eq:pv-position}
\end{equation}
Here, $\mathbf m_P$ is a mask vector learned independently by the power branch, and $\Pi_P\in\mathbb R^{L\times d_{\mathrm{model}}}$ is a learnable temporal positional encoding initialized with sinusoidal values.

An $n_P$-layer temporal Transformer models dependencies across the power tokens:
\begin{equation}
  Z_P=\operatorname{Transformer}_P\!\left(V_P^{(0)}\right).
  \label{eq:power-transformer}
\end{equation}
The Transformer has the same layer structure as the image branch but uses independent parameters.
Its output $Z_P\in\mathbb R^{L\times d_{\mathrm{model}}}$ contains the latent power representations.

\subsection{Horizon-queried cross-modal aggregation (HoCA)}
\label{sec:fusion}
\label{sec:enc-fusion}

Different prediction positions may require different cues from sky images and power observations.
HoCA uses a learnable query matrix $Q\in\mathbb R^{L\times d_{\mathrm{model}}}$ to retrieve information from the two modalities. Each query corresponds to one prediction position.

HoCA first applies layer normalization to the image and power representations.
The shared queries then retrieve information from each modality through parallel cross-attention:
\begin{equation}
  R_I=\operatorname{CrossAttn}_I(Q,Z_I),\qquad
  R_P=\operatorname{CrossAttn}_P(Q,Z_P).
  \label{eq:dual-attn}
\end{equation}
Each operator uses the corresponding normalized representation as both key and value.
The two branches have independent parameters. Normalization, learnable scaling, and the query residual are included in the operators.
The responses $R_I,R_P\in\mathbb R^{L\times d_{\mathrm{model}}}$ gather cues from each modality that are relevant to the queried position.

The two responses are combined through a feature-wise gate:
\begin{equation}
  G=\operatorname{Gate}(R_P,R_I),\qquad
  R_{\mathrm{fuse}}=G\odot R_I+(1-G)\odot R_P.
  \label{eq:fusion-weighted}
\end{equation}
The gate projects the concatenated responses to $d_{\mathrm{model}}$ features, followed by temperature scaling and a sigmoid activation.
The resulting $G\in(0,1)^{L\times d_{\mathrm{model}}}$ weights the image response, while $1-G$ weights the power response; $\odot$ denotes element-wise multiplication.
Because $G$ depends on the current modality responses, the fusion balance can vary across inputs, positions, and features.
This allows the gated fusion to favor one modality when the other is missing or its representation collapses.

The fused response is transformed and combined with the normalized modality representations:
\begin{equation}
  U=\operatorname{FFN}(R_{\mathrm{fuse}})+Z_I+Z_P.
  \label{eq:fusion-output}
\end{equation}
The FFN consists of two linear mappings with a GELU activation between them. The addition of $Z_I$ and $Z_P$ provides a bypass for the input representations.
The resulting joint sequence $U\in\mathbb R^{L\times d_{\mathrm{model}}}$ supplies multimodal context to the representation predictor.
The HoCA detail in Fig.~\ref{fig:inference-modules} omits the feed-forward network and input bypass.

\subsection{Self-supervised representation pretraining}
\label{sec:target}
\label{sec:pretrain}
\label{sec:enc-ema}
\label{sec:enc-loss}

Parts of the sky image and power inputs are masked during pretraining, and the model learns to infer the missing representations from the visible context.
PV-JEPA adopts a two-branch architecture with asymmetric updates.
The trainable prediction branch, termed the online branch, predicts representations from masked inputs, with its parameters updated by backpropagation.
The target branch processes unmasked inputs to provide reference representations, with its parameters updated by an exponential moving average of the corresponding online parameters.
This asymmetry avoids updating both branches with the matching-loss gradients, which could otherwise encourage highly similar outputs across different inputs without effectively exploiting their information.

\subsubsection{Online context and representation prediction}

The pretraining mapping in Eq.~\eqref{eq:pretrain-mapping} consists of a context encoder $f_\theta$ followed by a representation predictor $g_\phi$.
The encoders and HoCA form $f_\theta$, which produces the joint context:
\begin{equation}
  U^{\mathrm{ctx}}=f_\theta(I,P;\mathcal M_I,\mathcal M_P).
  \label{eq:online-enc}
\end{equation}
Here, $I$ and $P$ denote the paired input sequences, and $U^{\mathrm{ctx}}\in\mathbb R^{L\times d_{\mathrm{model}}}$ combines the visible information from both modalities.

The predictor adds its own learnable positional encoding before applying $n_g$ Transformer layers and output normalization:
\begin{equation}
  \begin{aligned}
    V_g^{(0)}&=U^{\mathrm{ctx}}+\Pi_g,\\
    V_g^{(n_g)}&=\operatorname{Transformer}_g\!\left(V_g^{(0)}\right),\\
    \widehat Z&=\operatorname{LN}_g\!\left(V_g^{(n_g)}\right)=g_\phi(U^{\mathrm{ctx}}).
  \end{aligned}
  \label{eq:representation-predictor}
\end{equation}
Here, $\Pi_g\in\mathbb R^{L\times d_{\mathrm{model}}}$ encodes position specifically for representation prediction.
The predictor uses the joint context to infer $\widehat Z\in\mathbb R^{L\times d_{\mathrm{model}}}$.

\subsubsection{Reference representations and learning objective}

The target encoder supplies reference representations for the online branch to predict.
It is initialized from the online encoder and shares its dual-modality encoding and HoCA architecture.
Its parameters receive no loss gradients and instead follow an exponential moving average (EMA) of the online parameters:
\begin{equation}
  \begin{aligned}
    \theta^{\mathrm{EMA}}&\leftarrow m\theta^{\mathrm{EMA}}+(1-m)\theta =\theta^{\mathrm{EMA}}+(1-m)\bigl(\theta-\theta^{\mathrm{EMA}}\bigr)
  \end{aligned}
  \label{eq:ema}
\end{equation}
Here, $\theta^{\mathrm{EMA}}$ and $\theta$ denote the target and online encoder parameters, respectively, and $m\in(0,1)$ is the momentum coefficient.
For fixed $m$, expanding the recursion over $N$ updates assigns a weight of $(1-m)m^{N-k}$ to the online parameters from update $k$.
Here, $N$ denotes the total update count, and $k$ identifies an earlier update.
The factor $m^{N-k}$ captures the exponential decay of historical contributions, whose influence persists longer as $m$ approaches $1$.
The incremental form expresses the same update as a step toward the online parameters, closing a fraction $(1-m)$ of the parameter gap.
A smaller $m$ therefore lets the target encoder track the online encoder more closely.

The target encoder processes unmasked inputs to produce reference representations at each position:
\begin{equation}
  Z^{\mathrm{ref}}=f_\theta^{\mathrm{EMA}}(I,P;\varnothing,\varnothing).
  \label{eq:predict-target}
\end{equation}
Here, $f_\theta^{\mathrm{EMA}}$ denotes the encoder whose parameters are updated through EMA and receive no gradients; $\varnothing$ indicates unmasked inputs.
Its output serves directly as the reference, without passing through the online predictor.

The $L_1$ matching loss is computed only at positions where at least one modality is masked.
For sample $b$, these positions form $\mathcal M_b=\mathcal M_{I,b}\cup\mathcal M_{P,b}$. The loss is
\begin{equation}
  \mathcal L_{\mathrm{L1}}=
  \frac{\displaystyle\sum_{b=1}^{B}\sum_{\tau\in\mathcal M_b}
  \left\|\widehat{\mathbf z}_{b,\tau}-\mathbf z^{\mathrm{ref}}_{b,\tau}\right\|_1}
       {d_{\mathrm{model}}\displaystyle\sum_{b=1}^{B}|\mathcal M_b|}.
  \label{eq:jepa}
\end{equation}
Here, $B$ is the batch size, $\tau$ indexes a temporal position, and $\widehat{\mathbf z}_{b,\tau}$ and $\mathbf z^{\mathrm{ref}}_{b,\tau}$ are the corresponding rows of the prediction and reference matrices.
The loss averages the errors over masked positions and feature dimensions, training the online branch to recover reference representations from visible context.

Two additional terms regularize the context representations at all positions, including those left visible.
Let $\mathbf u_{b,\tau}$ denote the context vector for sample $b$ at position $\tau$.
A two-layer projector $p$ maps these vectors to the regularization space, followed by global RMS normalization over the projected batch.
SIGReg~\citep{balestriero2025lejepa} is then applied to all $BL$ vectors:
\begin{equation}
  \mathcal L_{\mathrm{SIGReg}}=\frac{1}{BL}
  \operatorname{SIGReg}\!\left(p\!\left(\{\mathbf u_{b,\tau}\}_{b,\tau}\right)\right).
  \label{eq:sigreg-loss}
\end{equation}
Here, $p$ includes the global RMS normalization, and division by $BL$ normalizes the statistic by the number of vectors.
SIGReg encourages the projected representations to follow an isotropic Gaussian distribution.

The variance constraint separately measures how much the context representations vary across samples at the same position:
\begin{equation}
  \begin{aligned}
    \boldsymbol\mu_\tau&=\frac{1}{B}\sum_{b=1}^{B}\mathbf u_{b,\tau},\\
    r&=\frac{\frac{1}{BL}\sum_{b=1}^{B}\sum_{\tau=1}^{L}
      \|\mathbf u_{b,\tau}-\boldsymbol\mu_\tau\|_2^2}
      {\frac{1}{BL}\sum_{b=1}^{B}\sum_{\tau=1}^{L}\|\mathbf u_{b,\tau}\|_2^2+\epsilon},\\
    \mathcal L_{\mathrm{var}}&=\max(0,\gamma-r).
  \end{aligned}
  \label{eq:variance-loss}
\end{equation}
Here, $\boldsymbol\mu_\tau$ is the batch mean at position $\tau$, and $\epsilon$ is a small positive constant for numerical stability.
The ratio $r$ compares the energy remaining after this mean is removed with the total representation energy.
A penalty is applied when $r$ falls below the minimum energy ratio $\gamma$, discouraging representations dominated by components shared across samples.
The three terms form the total objective:
\begin{equation}
  \mathcal L_{\mathrm{pre}}=(1-\lambda_s)\mathcal L_{\mathrm{L1}}+\lambda_s\mathcal L_{\mathrm{SIGReg}}+\lambda_v\mathcal L_{\mathrm{var}},
  \label{eq:pretrain-total}
\end{equation}
where $\lambda_s$ controls the balance between matching and SIGReg, and $\lambda_v$ weights the variance constraint.
The matching term trains representation prediction, while SIGReg constrains the distribution and the variance term preserves sample-dependent variation.

\subsection{Cross-modal Masking Mixture (CoMIX)}
\label{sec:masking}
\label{sec:enc-masking}

Masking defines the information available to the online branch and therefore shapes the relationships learned during pretraining.
Adjacent sky images and power measurements are often similar, so isolated missing positions may be recovered through local interpolation.
Longer missing segments require broader temporal context, while masking one modality encourages the use of complementary information from the other.
In particular, masking the entire future segment prepares the model to predict without subsequent observations, as required in downstream forecasting.
CoMIX combines these tasks within one pretraining process to develop both temporal prediction and cross-modal completion capabilities.
The following subsections define the embedding replacement mechanism and then describe the masking strategies and their sampling probabilities.

\subsubsection{Mask sampling and embedding replacement}

CoMIX generates mask sets before replacing the selected embeddings.
For each pretraining sample, a sampler first generates the image and power mask sets:
\begin{equation}
  (\mathcal M_I,\mathcal M_P)=\operatorname{Sample}(L,T;\xi).
  \label{eq:mask-sample}
\end{equation}
Here, $\mathcal M_I,\mathcal M_P\subseteq\{1,\ldots,L\}$ contain the temporal positions to hide, and $\xi$ denotes the random choices made by the sampler.

The $\operatorname{Sample}()$ function first draws one strategy for each pretraining sample, then generates the paired mask sets according to that strategy.
Each strategy has a fixed sampling probability that controls its frequency throughout pretraining.
Let $\mathcal S$ denote the strategy set and $\pi_s$ the probability of selecting strategy $s$, with $\sum_{s\in\mathcal S}\pi_s=1$. The sampling process is
\begin{equation}
  \begin{aligned}
    s&\sim\operatorname{Categorical}(\{\pi_u\}_{u\in\mathcal S}),\\
    (\mathcal M_I,\mathcal M_P)&=\mathcal G_s(L,T;\xi).
  \end{aligned}
  \label{eq:mask-mixture}
\end{equation}
Here, $\mathcal G_s$ generates the paired masks for the selected strategy, and $\xi$ includes random choices such as segment start, length, and modality selection.

The sampled sets specify where to apply $\operatorname{Mask}()$, which replaces selected embeddings with a learnable vector while preserving the others.

For a token embedding $E_\tau$ at temporal position $\tau$, the operation is
\begin{equation}
  \widetilde E_\tau=
  \begin{cases}
    \mathbf m, & \tau\in\mathcal M,\\
    E_\tau, & \tau\notin\mathcal M.
  \end{cases}
  \label{eq:paired-mask-replacement}
\end{equation}
Here, $\mathcal M$ and $\mathbf m\in\mathbb R^{d_{\mathrm{model}}}$ are the mask set and mask vector for the selected modality.
The rule applies to every patch token of a masked image frame and to the single token of a masked power measurement.
Each modality uses its own learnable mask vector, shared across masked positions.

\subsubsection{Masking strategies}

\begin{figure}[!htbp]
  \centering
  \includegraphics[width=\linewidth]{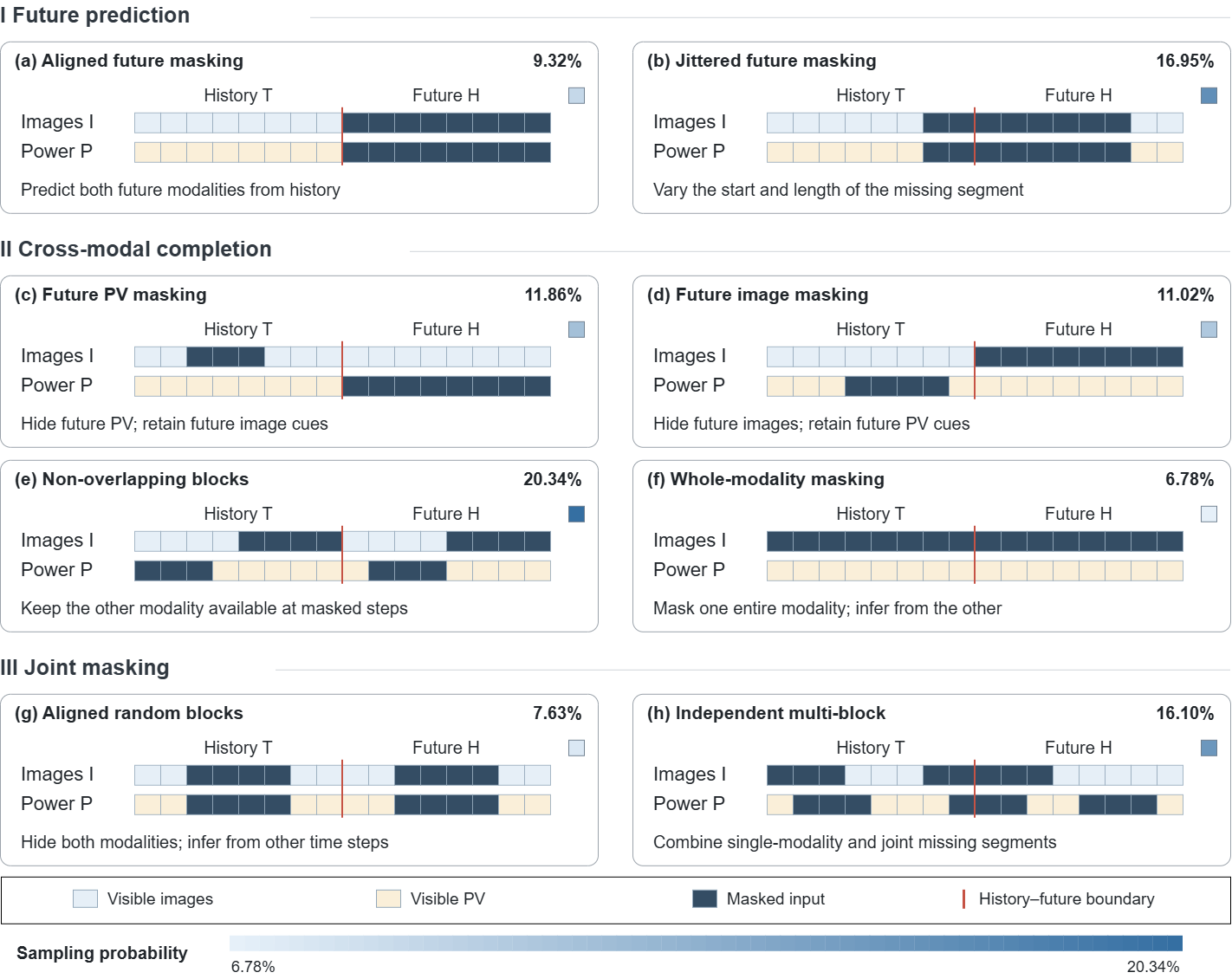}
  \caption{Paired masking strategies of CoMIX. Dark blocks indicate masked positions, and darker upper-right color markers indicate higher sampling probabilities; (b) randomly changes the start and length of the masked future segment.}
  \label{fig:masking}
\end{figure}

CoMIX groups its eight strategies into future-span prediction, cross-modal completion, and joint missingness (Fig.~\ref{fig:masking}).
The mixture combines targeted configurations with independent random-block sampling, giving specific relationships a recurring role in pretraining.
Future-span prediction matches the downstream objective, cross-modal completion emphasizes complementary modalities, and joint missingness requires context from other time steps.
The independent multi-block strategy adds varied missing-input combinations beyond these targeted configurations.

Mask generation first determines the segment length, then selects its position.
To reduce reliance on local interpolation, ordinary random blocks span at least $3$ consecutive steps; the aligned random-block strategy raises this minimum to $4$.
The jittered future masking strategy uses longer segments, covering $6$--$10$ steps in the default $16$-step sequence.
For ordinary random blocks, placement is restricted to unmasked intervals so that blocks within a modality cannot overlap, although they may touch.
Once a block length is chosen, the sampler selects uniformly among intervals long enough to accommodate it.
It then samples a valid starting position uniformly within the selected interval and repeats this procedure for subsequent blocks.
The procedure stops when no suitable interval remains or when another block would mask more than $80\%$ of the sequence.
The whole-modality strategy bypasses these placement rules to hide one complete modality.
Within these settings, the strategies below specify how missing segments are distributed across time and modalities.

\noindent\textbf{Future-span prediction.}
These two strategies mask the same continuous segment in both modalities but differ in how that segment is chosen.
The aligned future masking strategy hides all $H$ future positions and leaves the historical inputs visible.
This trains the model to infer future representations from history alone, matching the downstream forecasting task.
The jittered future masking strategy varies the segment length and shifts its start near the history--future boundary, potentially masking late historical positions or leaving some later positions visible.
This variation is intended to improve the generalization of the learned temporal representations.

\noindent\textbf{Cross-modal completion.}
Cross-modal completion uses three masking configurations: a single-modality future segment, non-overlapping blocks, and a whole modality.
The future-power and future-image masking strategies hide the future segment of one modality while retaining future observations in the other.
Additional random blocks mask the historical segment of the otherwise available modality.
The non-overlapping block masking strategy places missing segments at different times in the two modalities, keeping one modality visible whenever the other is masked.
The whole-modality masking strategy removes either the image or power sequence entirely.
These strategies encourage the model to exploit complementary information rather than rely on a single modality.

\noindent\textbf{Joint missingness.}
Joint missingness removes both image and power information at overlapping temporal positions.
The aligned random-block masking strategy applies the same missing segments to both modalities, requiring the model to infer their representations from other time steps.
The independent multi-block masking strategy samples several segments separately for each modality, so their overlap varies randomly across samples.
Some positions may lose only one modality, while others lose both.
This strategy increases mask diversity, exposing the model to mixed missing-input conditions that require temporal and cross-modal context.

\subsection{Supervised fine-tuning}
\label{sec:finetune}
\label{sec:stage2}
\label{sec:ft-freeze}
\label{sec:ft-head}

\label{sec:supervised-ft}

Supervised fine-tuning applies the ability learned during pretraining to infer masked representations for future power forecasting.
The slowly updated target branch is removed, and measured future power serves as the learning target instead.
The model takes only historical sky images and power as input, and mask vectors are placed at the $H$ future positions after embedding.
This fixed masking pattern matches the future-span prediction task used in pretraining.

The pretrained encoders and HoCA remain frozen, while the representation predictor and prediction head are fine-tuned.
The prediction head consists of two feed-forward layers with a GELU activation between them.
It is shared across future positions and maps each predicted representation to $K$ power quantiles.
The model is trained with pinball loss against the measured future power, averaged over batch samples, forecast steps, and quantile levels:
\begin{equation}
  \mathcal L_{\mathrm{sup}}=\frac{1}{BHK}
  \sum_{b=1}^{B}\sum_{h=1}^{H}\sum_{k=1}^{K}
    \rho_{\alpha_k}\!\left(P_{b,t+h}-\widehat P_{b,t+h}^{(\alpha_k)}\right),
  \qquad \rho_\alpha(e)=e\bigl(\alpha-\mathbf 1_{\{e<0\}}\bigr).
  \label{eq:supervised-loss}
\end{equation}
Here, $e$ is the difference between measured and predicted power, and $\mathbf 1_{\{e<0\}}$ is an indicator function.

\section{Experimental setup}
\label{sec:setup}

\subsection{Dataset}
\label{sec:data}

We use the public SKIPP'D dataset~\citep{nie2022skippd}, in which each sample pairs a sky image with a photovoltaic power measurement at the same timestamp.
Samples are collected at $2$~min intervals and grouped into forecasting windows. Each window contains $T=8$ historical samples and the following $H=8$ samples, corresponding to a $16$~min history and a $16$~min forecast horizon.

The training and validation data contain $171{,}184$ samples, split chronologically into $90\%$ for training and $10\%$ for validation.
For the default forecasting task, the training and validation sets contain $9{,}629$ and $1{,}069$ windows, respectively.
The training segment spans 2017-03-09 to 2019-09-03, and the validation segment spans 2019-09-03 to 2019-10-26.
Pretraining and supervised fine-tuning use the same training split.

The test set contains $431$ windows sampled with a stride of $16$ across $20$ dates from 2017-06-24 to 2019-10-19.
The test dates are interspersed throughout the training period, allowing evaluation of generalization across dates.
For evaluation by weather, test windows are grouped by their existing labels into $216$ sunny and $215$ cloudy windows.

Power is standardized using the training-set mean and standard deviation. Images are divided by $255$, and each channel is similarly standardized using training-set statistics.
Power is converted back to kW for evaluation.

\subsection{Experimental configuration}
\label{sec:impl}

PV-JEPA is implemented in Python 3.9 using PyTorch 2.6.0 and PyTorch Lightning 1.9.5. Training is performed on NVIDIA A6000 and A800 GPUs.

Both training stages use AdamW with a batch size of $32$ and a learning rate of $10^{-4}$, and are configured for up to $50$ epochs with early stopping. Pretraining uses overlapping windows extracted with a stride of $2$; its best checkpoint is from epoch $15$. Supervised fine-tuning uses a stride of $16$; its best checkpoint is from epoch $12$. The representation dimension is $256$, and the network and training configurations are listed in Table~\ref{tab:impl-net}.

The prediction head outputs five quantiles at levels $\{0.1,0.25,0.5,0.75,0.9\}$. We use the median as the point forecast and the $0.1$ and $0.9$ quantiles as the bounds of the $80\%$ prediction interval.
\begin{table}[htbp]
\caption{Model and training configuration.}
\label{tab:impl-net}
\centering
\begin{tabularx}{\linewidth}{@{}>{\raggedright\arraybackslash}p{2.9cm}>{\raggedright\arraybackslash}X@{}}
\toprule
Item & Value \\
\midrule
PV sequence branch & Pointwise tokens (patch length $1$, stride $1$); $2$-layer Transformer, $d_{\mathrm{model}}=256$; $4$ heads, feed-forward dimension $256$, dropout $0.1$, learnable sinusoidally initialized positional encoding \\
Sky image branch & ViT with $64\times64$ frames and patch size $8$ ($64$ tokens per frame); $2$ layers; $d_{\mathrm{model}}=256$, $4$ heads, feed-forward dimension $1024$, dropout $0.1$, maximum $16$ frames \\
Fusion layer & Learnable queries at each position; two cross-attention streams ($d_{\mathrm{model}}=256$, $4$ heads); feature-wise gate temperature $\kappa=0.1$; a two-layer MLP and input bypass after gating \\
Predictor & $2$-layer Transformer, $d_{\mathrm{model}}=256$, $4$ heads, feed-forward dimension $1024$, dropout $0.1$ \\
Prediction head & The main model uses quantiles $\{0.1,0.25,0.5,0.75,0.9\}$ and a shared two-layer network (hidden dimension $d_{\mathrm{model}}/2$); median point forecast; default output $H=8$ \\
\midrule
Pretraining & Sliding-window stride $2$; maximum $50$ epochs with early stopping; best checkpoint at epoch $15$; batch size $32$; AdamW, learning rate $10^{-4}$, weight decay $10^{-4}$; linear warm-up proportion $0.1$; gradient clipping $1.0$; minimum ordinary mask block length $3$, maximum multi-block sampling proportion $0.8$ \\
Second stage & Maximum $50$ epochs with early stopping; best checkpoint at epoch $12$; window stride $16$; batch size $32$; learning rate $10^{-4}$; the main model freezes the encoders and fusion module and updates the representation predictor and prediction head \\
Target encoder & Momentum update $\theta^{\mathrm{EMA}} \leftarrow m\theta^{\mathrm{EMA}}+(1-m)\theta$, $m=0.999$; no gradients \\
Pretraining objective & Mean $L_1$ representation loss at masked positions, SIGReg, and variance constraint; $\lambda_s=0.05$, $\lambda_v=1$, $\gamma=0.05$, $\epsilon=10^{-8}$ \\
Randomness & Default seed $42$; pretraining seeds $42/43/44$ \\
\bottomrule
\end{tabularx}
\end{table}

\begin{samepage}
\subsection{Evaluation metrics}
\label{sec:protocol}

We evaluate both point forecast accuracy and probabilistic forecast quality.
Point forecasts are evaluated using root mean squared error (RMSE), mean absolute error (MAE), the coefficient of determination $R^2$, and the skill score relative to persistence:
\begin{align}
\mathrm{RMSE} &= \sqrt{\frac{1}{n}\sum_{i=1}^{n}(y_i-\hat y_i)^2}, \label{eq:rmse}\\
\mathrm{MAE} &= \frac{1}{n}\sum_{i=1}^{n}|y_i-\hat y_i|, \label{eq:mae}\\
R^2 &= 1-\frac{\sum_{i=1}^{n}(y_i-\hat y_i)^2}{\sum_{i=1}^{n}(y_i-\bar y)^2}, \label{eq:r2}\\
\mathrm{skill} &= 1-\frac{\sum_{i=1}^{n}(y_i-\hat y_i)^2}{\sum_{i=1}^{n}(y_i-\hat y_i^{\mathrm{persist}})^2}. \label{eq:skill}
\end{align}
Here, $y_i$, $\hat y_i$, and $\bar y$ denote the observed value, predicted value, and mean observed value, respectively, and $n$ is the number of evaluation points. The persistence prediction $\hat y_i^{\mathrm{persist}}$ is the last value in the historical window.
For the default task, metrics are reported overall, separately for sunny and cloudy weather, and across forecast steps. RMSE and MAE are measured in kW.

Probabilistic forecasts are evaluated using the continuous ranked probability score (CRPS) \citep{hersbach2000decomposition}, prediction interval coverage probability (PICP), and mean prediction interval width (MPIW):
\begin{align}
\mathrm{CRPS}(F,y)&=\int_{-\infty}^{+\infty}\bigl[F(z)-\mathbf{1}(y\le z)\bigr]^2\,\mathrm{d}z, \label{eq:crps}\\
\mathrm{PICP}&=\frac{1}{n}\sum_{i=1}^{n}\mathbf{1}(L_i\le y_i\le U_i), \label{eq:picp}\\
\mathrm{MPIW}&=\frac{1}{n}\sum_{i=1}^{n}(U_i-L_i). \label{eq:mpiw}
\end{align}
Here, $F$ is the predictive cumulative distribution and $[L_i,U_i]$ is the prediction interval. We approximate CRPS on a common quantile grid and assess coverage using a reliability curve. CRPS and MPIW are measured in kW.
\end{samepage}

\subsection{Baseline models}
\label{sec:baselines}

We group the baselines by input and forecasting procedure to examine the roles of power history, cross-modal fusion, and future image synthesis.

\paragraph{Power sequence methods.}
Persistence carries the final historical power value forward to all future steps as a simple reference.
DLinear~\citep{zeng2023dlinear} decomposes the sequence into trend and residual components and predicts them separately using linear models. PatchTST~\citep{nie2023patchtst} divides the time series into local patches and uses a Transformer to model temporal dependencies. TimesNet~\citep{wu2023timesnet} converts the sequence into two-dimensional representations according to its dominant periods to capture intra-period and inter-period changes.
All three models are trained on historical power sequences from this dataset. They provide a reference for assessing multimodal forecasts against forecasts based on power history.

\paragraph{Image synthesis methods.}
ConvLSTM~\citep{shi2015convlstm} predicts future sky images using a convolutional recurrent architecture. PhyDNetGAN~\citep{leguen2020phydnet,nie2024skygpt} combines physical dynamics modeling with generative adversarial learning to synthesize future images. SkyGPT~\citep{nie2024skygpt} uses a physics-constrained generative model to sample multiple plausible future sky image trajectories.
All three methods use U-Net models to map synthesized images to power. The U-Net ensemble is obtained through $10$-fold cross-validation; its predictions, together with the sampled sky trajectories, support probabilistic power forecasting.
These baselines allow power forecasting performance to be compared across future-image synthesis and latent-representation prediction pipelines.

\paragraph{Multimodal methods.}
Xiong et al.~\citep{xiong2025multimodal} combine sky image generation and Transformer fusion. They use a neural stochastic differential equation to predict cloud motion features and a conditional diffusion model to synthesize multiple possible future sky image trajectories. A Transformer combines each trajectory with historical power data, and a Gaussian process approximation produces a predictive power distribution. The distributions from the generated trajectories are aggregated to account for uncertainty in the overall forecast.
This baseline compares the power forecasting performance of different multimodal modeling pipelines.

\section{Results and discussion}
\label{sec:results}

\subsection{Comparison with other models}
\label{sec:results-baseline}

\subsubsection{Overall performance}
The default task forecasts eight consecutive power values over the next $16$~min at $2$~min intervals. Table~\ref{tab:overall} compares overall performance at $4$, $8$, and $16$~min.
Our point forecast is the median of the rearranged quantiles.

\begin{table}[htbp]
\caption{Overall forecasting performance at different horizons.}
\label{tab:overall}
\centering
\begin{tabular}{@{}llrrrr@{}}
\toprule
Model & Horizon (min) & $R^2\uparrow$ & RMSE (kW)$\downarrow$ & MAE (kW)$\downarrow$ & skill$\uparrow$ \\
\midrule
\multirow{3}{*}{Persistence} & 4 & 0.9192 & 2.1530 & 0.9916 & 0.0000 \\
 & 8 & 0.8551 & 2.8560 & 1.4377 & 0.0000 \\
 & 16 & 0.7794 & 3.5528 & 2.1086 & 0.0000 \\
\midrule
\multirow{3}{*}{DLinear} & 4 & 0.9077 & 2.3018 & 1.3064 & -0.1430 \\
 & 8 & 0.8629 & 2.7772 & 1.6329 & 0.0544 \\
 & 16 & 0.7980 & 3.3994 & 2.2150 & 0.0845 \\
\midrule
\multirow{3}{*}{TimesNet} & 4 & 0.9220 & 2.1160 & \textbf{0.9598} & 0.0341 \\
 & 8 & 0.8755 & 2.6474 & 1.2268 & 0.1407 \\
 & 16 & 0.8062 & 3.3296 & 1.8010 & 0.1217 \\
\midrule
\multirow{3}{*}{PatchTST} & 4 & 0.9257 & 2.0652 & 1.0173 & 0.0799 \\
 & 8 & 0.8839 & 2.5558 & 1.2566 & 0.1991 \\
 & 16 & 0.8270 & 3.1465 & 1.7233 & 0.2156 \\
\midrule
\multirow{3}{*}{ConvLSTM} & 4 & 0.7984 & 3.4010 & 2.3610 & -1.4953 \\
 & 8 & 0.7821 & 3.5016 & 2.6325 & -0.5032 \\
 & 16 & 0.6583 & 4.4214 & 3.5086 & -0.5488 \\
\midrule
\multirow{3}{*}{PhyDNetGAN} & 4 & 0.8750 & 2.6783 & 1.6375 & -0.5475 \\
 & 8 & 0.8606 & 2.8011 & 1.7464 & 0.0380 \\
 & 16 & 0.7922 & 3.4484 & 2.2081 & 0.0579 \\
\midrule
\multirow{3}{*}{SkyGPT} & 4 & 0.8431 & 3.0007 & 1.9820 & -0.9424 \\
 & 8 & 0.8390 & 3.0098 & 1.9213 & -0.1106 \\
 & 16 & 0.8037 & 3.3513 & 2.0884 & 0.1102 \\
\midrule
\multirow{3}{*}{Xiong et al.~\citep{xiong2025multimodal}} & 4 & 0.9116 & 2.2526 & 1.3224 & -0.0947 \\
 & 8 & 0.8647 & 2.7597 & 1.6374 & 0.0663 \\
 & 16 & 0.8081 & 3.3134 & 2.1279 & 0.1302 \\
\midrule
\multirow{3}{*}{PV-JEPA (multi-quantile)} & 4 & \textbf{0.9283} & \textbf{2.0290} & 0.9786 & \textbf{0.1119} \\
 & 8 & \textbf{0.9037} & \textbf{2.3277} & \textbf{1.1056} & \textbf{0.3357} \\
 & 16 & \textbf{0.8450} & \textbf{2.9782} & \textbf{1.4685} & \textbf{0.2973} \\
\bottomrule
\end{tabular}
\end{table}

PV-JEPA achieves the lowest RMSE and highest $R^2$ at all three reported horizons, and the lowest MAE at $8$ and $16$~min.
At $16$~min, its RMSE is $5.3\%$ lower than that of PatchTST, the best power time-series baseline. Its MAE is $31.0\%$ lower than that of the multimodal baseline of Xiong et al. and lower than those of the other baselines, indicating that predictive representations can support accurate power forecasts.
At the shorter $4$~min horizon, TimesNet has a slightly lower MAE than our model. Its FFT-based period folding and 2D convolution introduce local-neighborhood and periodic-phase priors, helping capture strong local and periodic structures in short windows and favoring prediction at very short horizons.

\subsubsection{Performance at longer horizons}
\label{sec:results-horizon}
\label{sec:results-horizon30}
\label{sec:results-degradation}
\begin{figure}[!htbp]
  \centering
  \includegraphics[width=\linewidth]{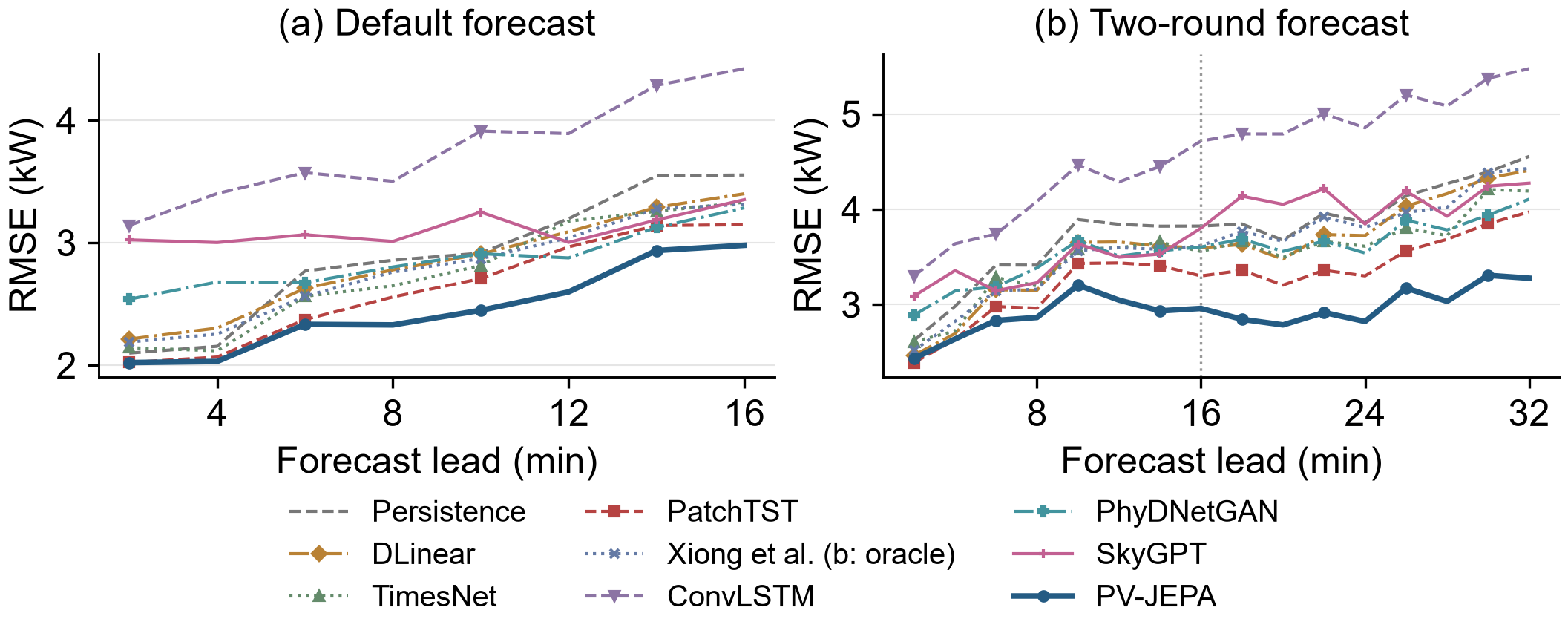}
  \caption{Error at each forecast point. (a) Default $16$~min task; (b) nominal $32$~min task, with the dashed line marking the end of the first round. For the second round, the method of Xiong et al. selects a first-round trajectory using a true future image.}
  \label{fig:horizon-regime}
\end{figure}

Figure~\ref{fig:horizon-regime}a shows that, within the original $16$~min forecasting range, PV-JEPA and PatchTST have similar errors at the first two forecast points. From $6$~min onward, PV-JEPA maintains the lowest RMSE and pulls ahead of the other baselines at later horizons.

To assess longer horizons, we extend the forecast range to a nominal $32$~min using $429$ windows that differ from those of the default task, including $19$ windows spanning calendar days; consequently, the first halves of the two sets of curves do not match exactly. PV-JEPA forecasts the first $16$~min from historical observations, then uses those power forecasts and repeated copies of the last known sky image to forecast the following $16$~min. The image-generation baselines instead use future sky images generated in the first round as second-round inputs and map the generated images to power. The method of Xiong et al. generates $10$ future sky trajectories in the first round and selects the one closest to the true future image as the image input for the second round. SkyGPT continues each generated trajectory separately into the second round and averages the resulting power predictions.

Beyond $16$~min, PV-JEPA retains the lowest RMSE among the compared methods (Fig.~\ref{fig:horizon-regime}b). Its second-round RMSE fluctuates between approximately $2.79$ and $3.31$~kW, without a sustained increase across the entire interval. At $32$~min, its RMSE is $3.28$~kW, compared with $3.97$~kW for PatchTST and $4.27$~kW for SkyGPT; SkyGPT's $R^2$ is $0.6793$. These results indicate that, under this two-round setup, PV-JEPA maintains a forecasting advantage beyond the original horizon while reusing predicted power and the last observed sky image.

\subsubsection{Forecasting performance under different weather conditions}
\label{sec:results-ramp}
Table~\ref{tab:regime-16} compares performance at $16$~min for sunny and cloudy test windows. Power varies relatively smoothly on sunny days, and all models generally forecast well. Changing cloud cover can cause fluctuations under cloudy conditions, when forecast errors generally increase.
PV-JEPA achieves the lowest RMSE and MAE and the highest $R^2$ under both conditions. Relative to the baseline with the lowest RMSE in each weather group, its RMSE is approximately $39.3\%$ lower for sunny windows and $4.7\%$ lower for cloudy windows.
Cloud information from sky images may complement historical power and help the model adapt to power changes under different weather conditions.

\begin{table}[htbp]
\caption{Forecasting performance under different weather conditions at 16 min.}
\label{tab:regime-16}
\centering
\begin{tabularx}{\linewidth}{@{}l*{6}{>{\centering\arraybackslash}X}@{}}
\toprule
\multirow{2}{*}{Model} & \multicolumn{2}{c}{$R^2\uparrow$} & \multicolumn{2}{c}{RMSE (kW)$\downarrow$} & \multicolumn{2}{c}{MAE (kW)$\downarrow$} \\
\cmidrule(lr){2-3}\cmidrule(lr){4-5}\cmidrule(lr){6-7}
 & sunny & cloudy & sunny & cloudy & sunny & cloudy \\
\midrule
Persistence & 0.9733 & 0.5547 & 1.2045 & 4.8832 & 1.0132 & 3.2091 \\
DLinear & 0.9551 & 0.6132 & 1.5618 & 4.5514 & 1.3157 & 3.1185 \\
TimesNet & 0.9940 & 0.5910 & 0.5687 & 4.6797 & 0.4724 & 3.1357 \\
PatchTST & 0.9927 & 0.6368 & 0.6282 & 4.4103 & 0.5287 & 2.9234 \\
Xiong et al.~\citep{xiong2025multimodal} & 0.9583 & 0.6315 & 1.5047 & 4.4423 & 1.2236 & 3.0365 \\
ConvLSTM & 0.8003 & 0.4718 & 3.2944 & 5.3183 & 2.8836 & 4.1364 \\
PhyDNetGAN & 0.9664 & 0.5891 & 1.3514 & 4.6908 & 1.0396 & 3.3821 \\
SkyGPT & 0.9768 & 0.6032 & 1.1228 & 4.6095 & 0.7942 & 3.3887 \\
PV-JEPA (multi-quantile) & \textbf{0.9978} & \textbf{0.6702} & \textbf{0.3452} & \textbf{4.2024} & \textbf{0.2174} & \textbf{2.7255} \\
\bottomrule
\end{tabularx}
\end{table}

\begin{figure}[!htbp]
  \centering
  \includegraphics[width=\linewidth]{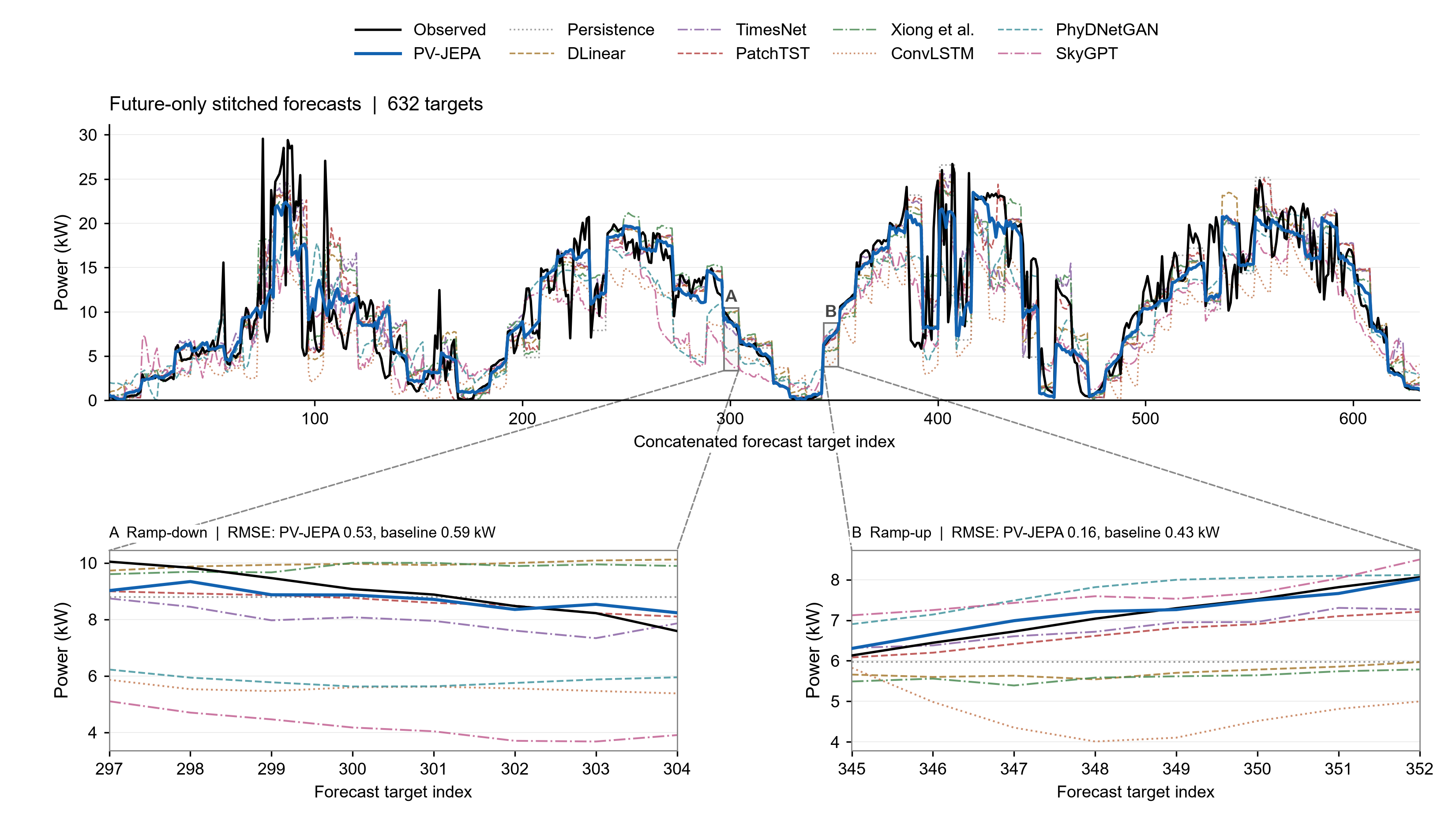}
  \caption{Power forecast waveforms and local enlargements. The main panel stitches the final $8$ forecast steps ($2$--$16$~min) of each window, omitting historical inputs and calendar gaps. The black line shows measured power and colored lines show forecasts; boxes A and B and connecting lines mark the enlarged regions.}
  \label{fig:ramp-waveform}
\end{figure}

Under cloudy conditions, cloud motion and occlusion can cause rapid increases or decreases in photovoltaic power over short periods. Such changes are commonly called ramp events~\citep{zhang2026skybimamba}.
To illustrate forecasting behavior during rapid changes, Fig.~\ref{fig:ramp-waveform} presents stitched power forecasts and enlarges one decreasing and one increasing segment.
PV-JEPA follows the observed trends reasonably well during the decrease in region A and the increase in region B, with local RMSE values of $0.53$ and $0.16$~kW, respectively.
These results illustrate the proposed framework's ability to track the rapid power changes shown.

\subsubsection{Inference efficiency}
\label{sec:inference-efficiency}
To compare the computational costs of power sequence, multimodal, and image synthesis methods, we measure inference efficiency for the default $16$~min task on an NVIDIA RTX A6000.
Preprocessed inputs reside on the GPU, and timing includes the forward pass and conversion to physical units. Each method is warmed up and timed repeatedly. Table~\ref{tab:inference-efficiency} reports mean times for a single sample and a batch of $32$. The method of Xiong et al. is timed $10$ times; SkyGPT is warmed up twice and timed three times; PatchTST is measured in three rounds, each with $10$ warm-up runs and $30$ timed runs; and the remaining methods are timed $30$ times. For batch timing, SkyGPT processes the $32$ windows in groups of $4$, while Xiong et al. predict power window by window after parallel image generation.

\begin{table}[htbp]
\caption{Inference efficiency for the 16 min task.}
\label{tab:inference-efficiency}
\centering
\begin{tabularx}{\linewidth}{@{}l*{3}{>{\centering\arraybackslash}X}@{}}
\toprule
Method & Loaded parameters (M) & Single sample (ms) & Batch (ms) \\
\midrule
PatchTST & 0.21 & 4.25 & \textbf{4.69} \\
ConvLSTM & 2.36 & 24.32 & 449.37 \\
PhyDNetGAN & 3.25 & 79.76 & 116.58 \\
SkyGPT & 102.27 & 13891 & 247849 \\
Xiong et al. & 592.97 & 113094 & 654500 \\
PV-JEPA & 4.86 & 4.27 & 25.31 \\
\bottomrule
\end{tabularx}
\end{table}

Compared with power sequence methods, PV-JEPA processes both sky images and historical power. PatchTST uses only historical power; its small input tensors and uniform computational path facilitate parallel batch processing. Its batch time is $4.69$~ms, close to its single-sample time of $4.25$~ms. PV-JEPA has a comparable single-sample time of $4.27$~ms and takes $25.31$~ms for a batch of $32$. Using sky images to supplement cloud information, PV-JEPA reduces RMSE by $5.3\%$ at $16$~min relative to PatchTST while maintaining low single-sample inference time.

Compared with image synthesis methods, PV-JEPA maps a $256$-dimensional predicted representation to power at each future point without reconstructing $64\times64\times3$ sky images frame by frame, resulting in lower inference cost. The method of Xiong et al. uses a diffusion model with $20$ denoising steps to generate $10$ future sky trajectories, then predicts power for each. The repeated image synthesis and prediction lead to a single-sample time of $113.09$~s.

\subsubsection{Few-shot analysis}
\label{sec:few-shot-baselines}
Table~\ref{tab:few-shot} compares PV-JEPA with power sequence, image synthesis, and multimodal methods under different amounts of downstream supervision. In the $5\%$ setting, the power sequence models are trained on the same $481$ windows. The two-stage methods retain their existing first-stage training and use those windows for downstream power forecasting. SkyGPT and the method of Xiong et al. reuse image generators pretrained on the full training images, while PV-JEPA reuses its pretrained encoders and HoCA. Under $5\%$ supervision, SkyGPT trains one U-Net, PV-JEPA uses an MLP point head, and the method of Xiong et al. trains its second-stage multimodal model, including the Transformer and GPA. The table pools results over all eight forecast points in the next $16$~min.

\begin{table}[htbp]
\caption{Forecasting performance at different amounts of supervision.}
\label{tab:few-shot}
\centering
\begin{tabularx}{\linewidth}{@{}l*{6}{>{\centering\arraybackslash}X}@{}}
\toprule
\multirow{2}{*}{Model} & \multicolumn{3}{c}{$100\%$ supervision} & \multicolumn{3}{c}{$5\%$ supervision} \\
\cmidrule(lr){2-4}\cmidrule(lr){5-7}
 & $R^2\uparrow$ & RMSE (kW)$\downarrow$ & MAE (kW)$\downarrow$ & $R^2\uparrow$ & RMSE (kW)$\downarrow$ & MAE (kW)$\downarrow$ \\
\midrule
DLinear & 0.8581 & 2.8541 & 1.6787 & 0.8557 & 2.8778 & 1.6909 \\
TimesNet & 0.8643 & 2.7909 & 1.3176 & 0.8563 & 2.8719 & 1.5896 \\
PatchTST & 0.8772 & 2.6545 & 1.3143 & 0.8562 & 2.8728 & 1.5872 \\
SkyGPT & 0.8311 & 3.1131 & 1.9717 & 0.8157 & 3.2519 & 2.3280 \\
Xiong et al. & 0.8623 & 2.8110 & 1.6783 & 0.8392 & 3.0378 & 1.8434 \\
PV-JEPA & \textbf{0.8927} & \textbf{2.4818} & \textbf{1.1733} & \textbf{0.8891} & \textbf{2.5226} & \textbf{1.3794} \\
\bottomrule
\end{tabularx}
\end{table}

Under full supervision, PV-JEPA has an RMSE of $2.4818$~kW, lower than the listed baselines. With $5\%$ of supervised windows, PV-JEPA achieves an $R^2$ of $0.8891$ and an RMSE of $2.5226$~kW, lower than the RMSE of each of the three power sequence baselines, indicating that pretrained representations support power forecasting with a small amount of labeled data. The RMSE values of SkyGPT and the method of Xiong et al. in this few-shot setting are $3.2519$ and $3.0378$~kW, respectively. The few-shot RMSE values of the three power sequence methods range from $2.87$ to $2.88$~kW; DLinear remains close to its full-supervision result, while the error increases are more pronounced for TimesNet and PatchTST.

\subsection{Ablation experiments}
\label{sec:results-origin}
\label{sec:results-ablation}
\label{sec:results-ablation-target}
\label{sec:results-ablation-cross}
\label{sec:results-ablation-mask}
\label{sec:results-ablation-reg}
To assess the contribution of each design, we construct variants by replacing pretraining tasks or adjusting key components. We examine both pretraining strategy and downstream fine-tuning. All configurations in this section use an MLP point head for consistent comparison; their results are interpreted separately from the multi-quantile head results above.

\subsubsection{Pretraining strategy}
To analyze the effects of pretraining design, we construct the following variants and compare forecasting performance under the same downstream setting.

\noindent\textbf{Joint update (Joint):} The context and target branches share the same encoder, and both receive matching-loss gradients. SIGReg and the variance constraint are retained to examine the role of target-branch design.

\noindent\textbf{Image context (Img):} All power inputs to the online branch are masked during pretraining, and representations at image-masked positions are predicted to examine the role of power context.

\noindent\textbf{Power context (PV):} All image inputs to the online branch are masked during pretraining, and representations at power-masked positions are predicted to examine the role of image context.

\noindent\textbf{Direct concatenation (Concat):} Sky image and power representations are directly concatenated and projected in place of HoCA to examine the effect of the cross-modal fusion method.

\noindent\textbf{Fixed future span (Fut):} A single fixed masking pattern is used throughout pretraining: the last $8$ steps are masked and their representations are predicted from the first $8$ steps. This replaces the mixed pretraining tasks to examine the effect of multiple missingness patterns.

\noindent\textbf{Single-block mask (Block):} A contiguous block of length $4$ is independently masked in each modality in place of the CoMIX mixture to examine the effect of combining different masking tasks.

\begin{table}[htbp]
\caption{Ablation of pretraining strategies.}
\label{tab:ablation}
\centering
\begin{tabular*}{\linewidth}{@{\extracolsep{\fill}}lrrrr@{}}
\toprule
Variant & RMSE (kW)$\downarrow$ & MAE (kW)$\downarrow$ & $R^2\uparrow$ & MAE reduction \\
\midrule
Proposed & \textbf{2.4769} & \textbf{1.2377} & \textbf{0.8931} & --- \\
Joint & 3.1163 & 2.0266 & 0.8308 & 38.9\% \\
Img & 2.8230 & 1.8437 & 0.8611 & 32.9\% \\
PV & 2.6411 & 1.3641 & 0.8785 & 9.3\% \\
Concat & 2.5171 & 1.2865 & 0.8896 & 3.8\% \\
Fut & 2.6817 & 1.4119 & 0.8747 & 12.3\% \\
Block & 2.6366 & 1.3218 & 0.8789 & 6.4\% \\
\bottomrule
\end{tabular*}
\end{table}

Table~\ref{tab:ablation} shows that the proposed configuration outperforms the completed variants on all metrics. The joint-update variant has the largest error increase. Sharing the encoder and allowing gradients on both sides may encourage the context and target outputs to converge toward uninformative representations, weakening the learning signal and potentially leading to representation collapse. This could impair the ability to infer masked representations for downstream forecasting. Because the variant changes both target-weight updates and gradient propagation, the result reflects their combined effects. Performance declines for both unimodal contexts, more noticeably when only image context is retained. Recent power records provide cues about changes near the forecast origin, while sky images add cloud observations. The stronger performance with both modalities highlights the benefit of combining their complementary information. Replacing HoCA with direct concatenation increases MAE from $1.2377$ to $1.2865$~kW. Simple concatenation can therefore use multimodal information, although cross-modal interaction achieves lower error in this comparison. Both fixed future spans and single-block masking perform worse than mixed masking, suggesting that combining different masking tasks helps the model learn representations suitable for downstream forecasting.

\subsubsection{Downstream fine-tuning}
\label{sec:results-protocol}
\label{sec:results-jepa}
To assess the trade-off between downstream adaptation and forecasting performance, we compare the proposed parameter-update scheme with head-only training and end-to-end training from scratch.

\noindent\textbf{Head-only training:} The pretrained encoders, HoCA, and representation predictor are fixed, and only the power forecasting head is updated to examine the usability of fixed representations.

\noindent\textbf{End-to-end training from scratch:} The entire model is trained on supervised data without pretrained weights as a direct supervised learning baseline.

\begin{table}[htbp]
\caption{Comparison of downstream fine-tuning configurations.}
\label{tab:supervised-budget}
\centering
\begin{tabularx}{\linewidth}{@{}l*{3}{>{\centering\arraybackslash}X}@{}}
\toprule
Configuration & $R^2\uparrow$ & RMSE (kW)$\downarrow$ & MAE (kW)$\downarrow$ \\
\midrule
Proposed & \textbf{0.8932} & \textbf{2.475} & \textbf{1.238} \\
Head-only training & 0.8906 & 2.505 & 1.308 \\
End-to-end from scratch & 0.8870 & 2.547 & 1.287 \\
\bottomrule
\end{tabularx}
\end{table}

Table~\ref{tab:supervised-budget} shows that the proposed method achieves an RMSE of $2.475$~kW and an MAE of $1.238$~kW. Relative to head-only training, these errors are reduced by approximately $1.2\%$ and $5.4\%$, respectively. Relative to end-to-end training from scratch, the reductions are approximately $2.8\%$ and $3.8\%$. Among the configurations compared, this selective fine-tuning scheme offers the best forecasting performance without updating the full model.

\subsection{Probabilistic forecasting}
\label{sec:results-prob}
The multi-quantile head maps future representations directly to point forecasts and prediction intervals. To evaluate this simple design for uncertainty quantification, we compare it with alternative probabilistic outputs within PV-JEPA using CRPS, prediction interval coverage probability (PICP), and mean prediction interval width (MPIW).
We consider three output types: quantile regression, an ensemble empirical distribution, and a parameterized distribution. Quantile regression includes a standard head that directly outputs quantiles and a deep lattice network (DLN)~\citep{erdmann2026lattice} that generates quantiles using monotonicity-constrained lattices adapted to PV-JEPA's future representations. The ensemble empirical distribution is constructed from the predictions of ten MLP point heads trained on date-based folds, with the pretrained encoders and representation predictor frozen. The parameterized distribution is a Gaussian distribution whose parameters are predicted by a Gaussian process approximation (GPA) head.

The standard head's quantile outputs are first rearranged in ascending order, and CRPS is then approximated for each method on the common grid $\{0.1,0.3,0.5,0.7,0.9\}$. Missing grid points are linearly interpolated from adjacent quantiles, and MLP ensemble quantiles are linearly interpolated from the ten member predictions. The nominal $50\%$ and $80\%$ intervals use quantiles $[0.25,0.75]$ and $[0.1,0.9]$, respectively.

\begin{table}[htbp]
\caption{Comparison of probabilistic outputs for the 16 min task.}
\label{tab:probability-summary}
\centering
\begin{tabularx}{\linewidth}{@{}p{1.8cm}*{5}{>{\centering\arraybackslash}X}@{}}
\toprule
\multirow{2}{*}{Output} & \multirow{2}{*}{\shortstack{CRPS$\downarrow$\\(kW)}} & \multicolumn{2}{c}{PICP} & \multicolumn{2}{c}{MPIW (kW)} \\
\cmidrule(lr){3-4}\cmidrule(lr){5-6}
 & & $50\%$ & $80\%$ & $50\%$ & $80\%$ \\
\midrule
\multicolumn{1}{@{}l}{Quantile} & 0.8887 & 0.4588 & 0.8144 & 1.7938 & 3.6337 \\
\multicolumn{1}{@{}l}{DLN} & 0.9904 & 0.4898 & 0.7129 & 0.9419 & 2.0836 \\
\multicolumn{1}{@{}l}{MLP ensemble} & 1.1828 & 0.2631 & 0.4287 & 0.3168 & 0.5701 \\
\multicolumn{1}{@{}l}{GPA} & 2.2009 & 0.6030 & 0.9304 & 6.8590 & 12.3165 \\
\bottomrule
\end{tabularx}
\end{table}

Table~\ref{tab:probability-summary} shows that the standard multi-quantile head has the lowest approximate CRPS among the compared outputs, with a PICP of $81.44\%$ for its nominal $80\%$ interval. DLN's $50\%$ interval has a PICP close to the nominal level, but its $80\%$ interval is narrower and has a PICP of $71.29\%$. The MLP ensemble produces even narrower $50\%$ and $80\%$ intervals, with MPIWs of $0.3168$ and $0.5701$~kW, respectively. Its member predictions are too concentrated to capture the observed values reliably: the corresponding PICPs are $26.31\%$ and $42.87\%$. GPA produces wider intervals. Together, these results support the standard multi-quantile head as a simple and effective choice for probabilistic forecasting.

\begin{figure}[!htbp]
  \centering
  \includegraphics[width=.82\linewidth]{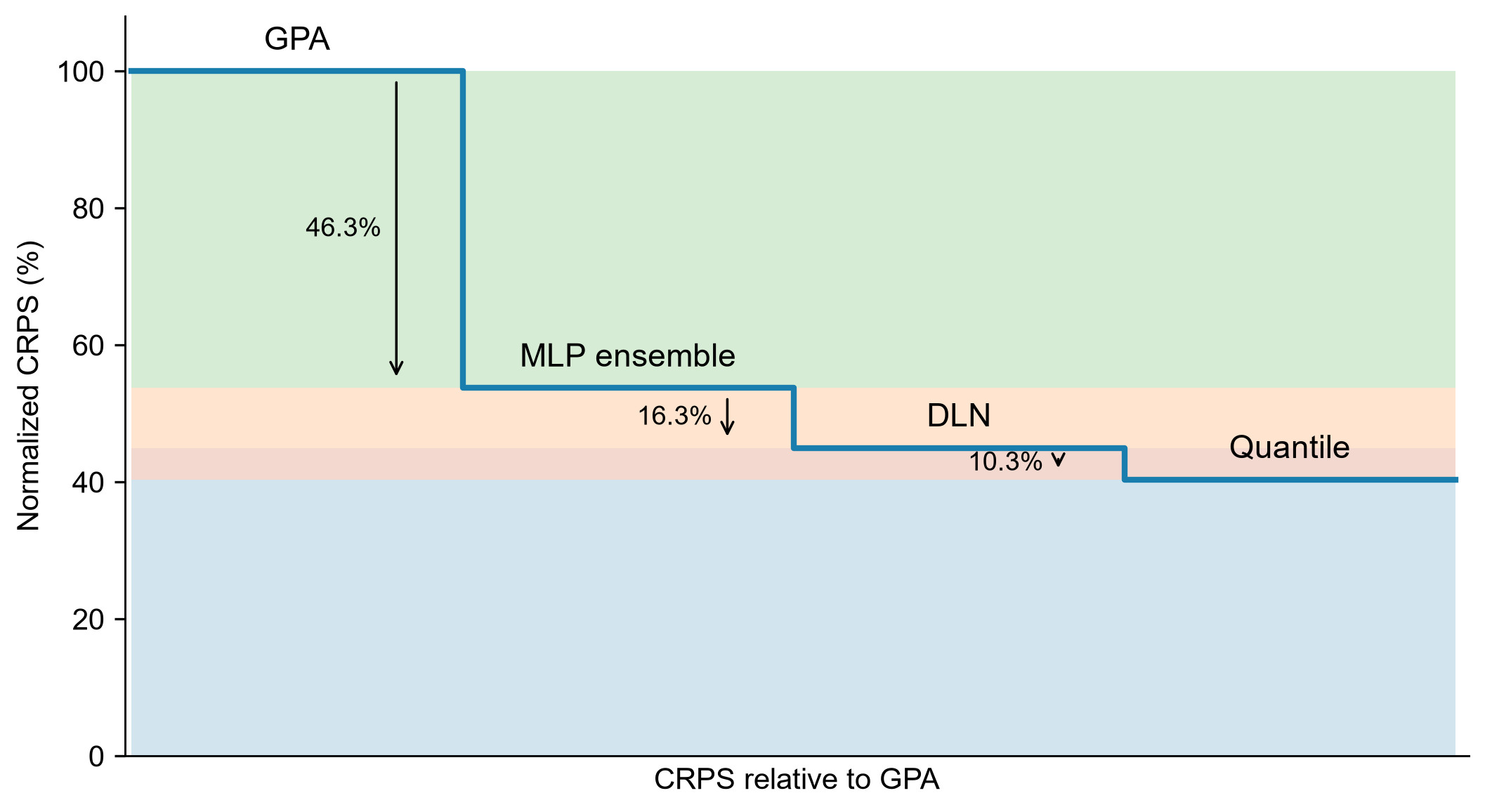}
  \caption{Comparison of normalized CRPS. The common-grid approximate CRPS of GPA is set to $100\%$; arrows indicate relative reductions between adjacent configurations.}
  \label{fig:prob-crps}
\end{figure}

Figure~\ref{fig:prob-crps} compares approximate CRPS across outputs using GPA as a reference; the standard multi-quantile head obtains the lowest score.

\begin{figure}[!htbp]
  \centering
  \includegraphics[width=\linewidth]{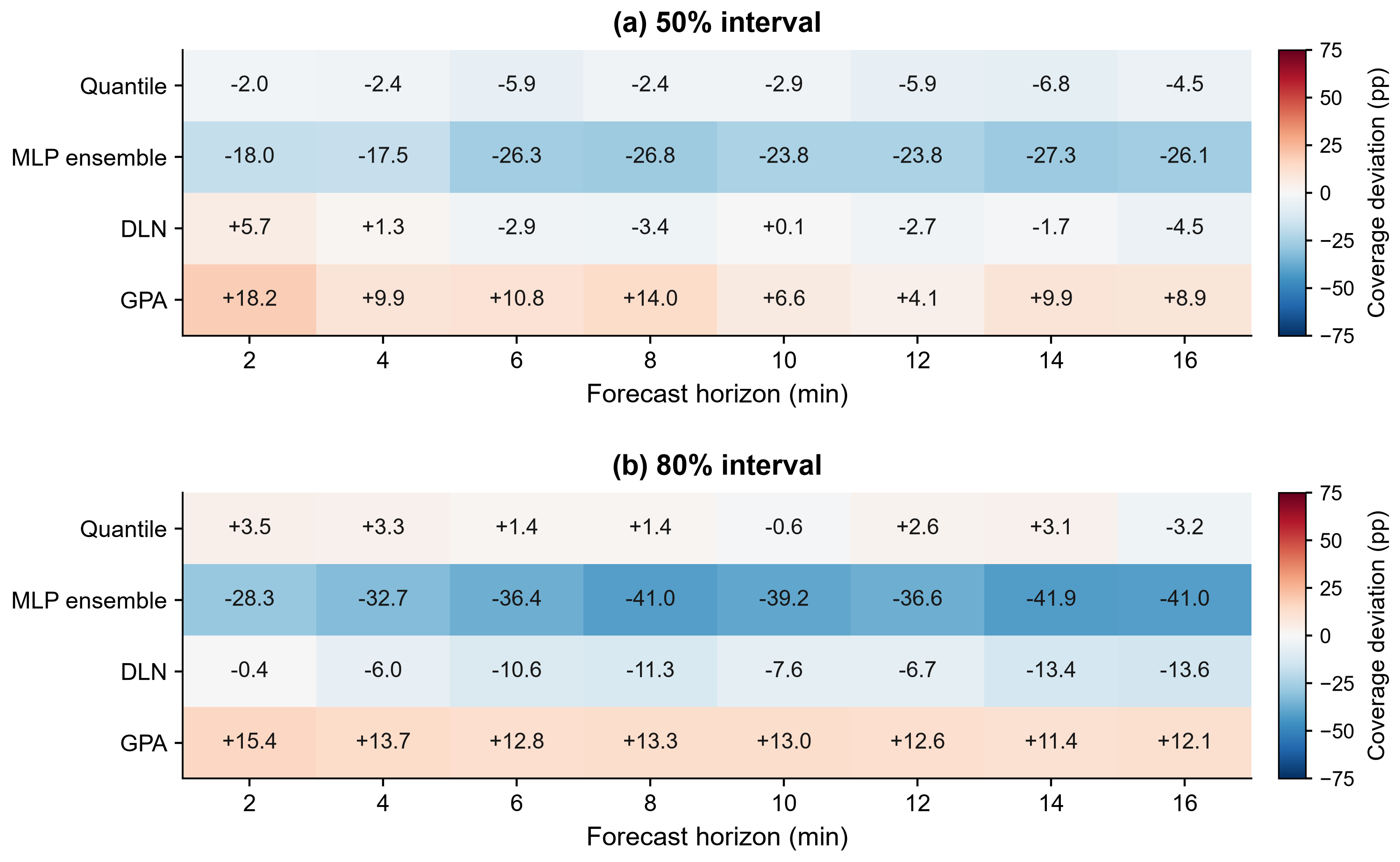}
  \caption{Coverage deviation by forecast step. (a) Nominal $50\%$ intervals; (b) nominal $80\%$ intervals. Cell values are empirical minus nominal coverage in percentage points. Blue indicates undercoverage and red indicates overcoverage, with a common color scale.}
  \label{fig:prob-diagnostics}
\end{figure}

The standard multi-quantile head's $80\%$ prediction interval also achieves a PICP close to the nominal level at each forecast step (Fig.~\ref{fig:prob-diagnostics}). Across the $431$ test windows at each step, its PICP deviates from $80\%$ by approximately $-3.2$ to $+3.5$ percentage points.
DLN's $80\%$ interval exhibits more pronounced undercoverage at longer forecast horizons. The ten-fold MLP ensemble's PICP is substantially below the nominal level at all horizons, whereas GPA's PICP is higher. For the standard head, the nominal $50\%$ interval has an overall PICP of $45.88\%$ and falls below the nominal level at every step; its closer agreement with the nominal level is therefore mainly observed for the $80\%$ interval.

\subsection{Robustness analysis}
\label{sec:input-robustness}
\begin{figure}[!htbp]
  \centering
  \includegraphics[width=\linewidth]{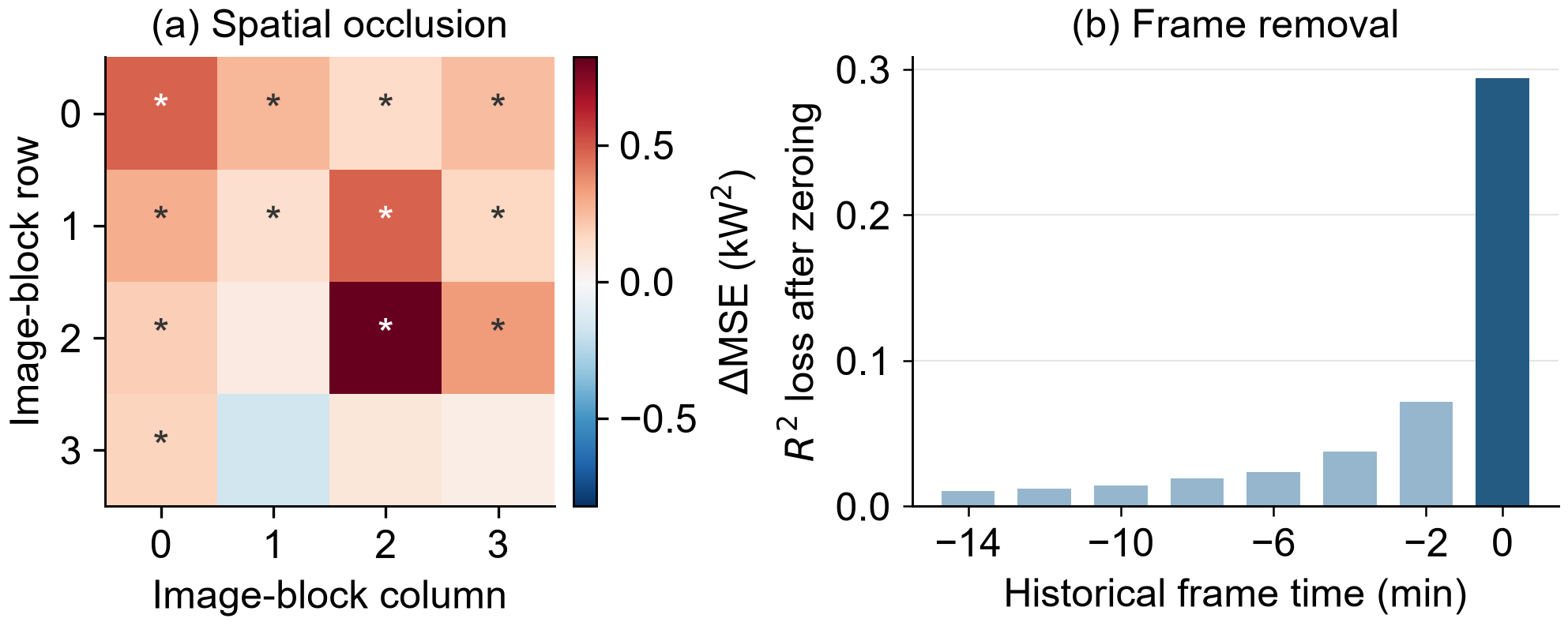}
  \caption{Input occlusion experiments. (a) MSE after occlusion minus MSE before occlusion; stars indicate $95\%$ confidence intervals excluding zero. (b) Decrease in $R^2$ after simultaneously setting the image and power at the corresponding historical time to zero.}
  \label{fig:interp}
\end{figure}

To assess robustness to missing historical information, we use an MLP point head and compare forecasts before and after spatial and temporal occlusion (Fig.~\ref{fig:interp}). The spatial experiment masks regions of sky images, whereas the temporal experiment masks both modalities at selected historical time steps.

In the spatial occlusion experiment, historical power remains unchanged. Each $64\times64$-pixel sky image is divided into a grid of $4\times4$ regions, each measuring $16\times16$ pixels. For each experiment, the same region is set to zero across all $8$ historical frames. Figure~\ref{fig:interp}(a) shows that occluding different positions affects forecast error differently: the $95\%$ confidence intervals of the error changes exclude zero for $12$ of the $16$ regions. A region near the center has the largest effect, increasing MSE by approximately $0.82$~kW$^2$ after occlusion. Errors decrease slightly for some regions, but their confidence intervals include zero, so the observed decreases do not provide clear evidence that occlusion improves prediction. This result reflects the aggregate response of test samples at fixed image coordinates.

In the temporal occlusion experiment, power and the sky image at one historical time are simultaneously set to zero. Figure~\ref{fig:interp}(b) shows that occlusion closer to the forecast origin causes a larger decrease in $R^2$. When the most recent time is occluded, $R^2$ decreases from $0.8931$ to $0.5994$. This indicates that under this forecasting configuration, the model is more sensitive to recent joint observations of power and sky images.

\subsection{Interpretability analysis}
\label{sec:visual-input}
\subsubsection{Analysis of pretrained representations}
\label{sec:representation-similarity}
\begin{figure}[!htbp]
  \centering
  \includegraphics[width=.72\linewidth]{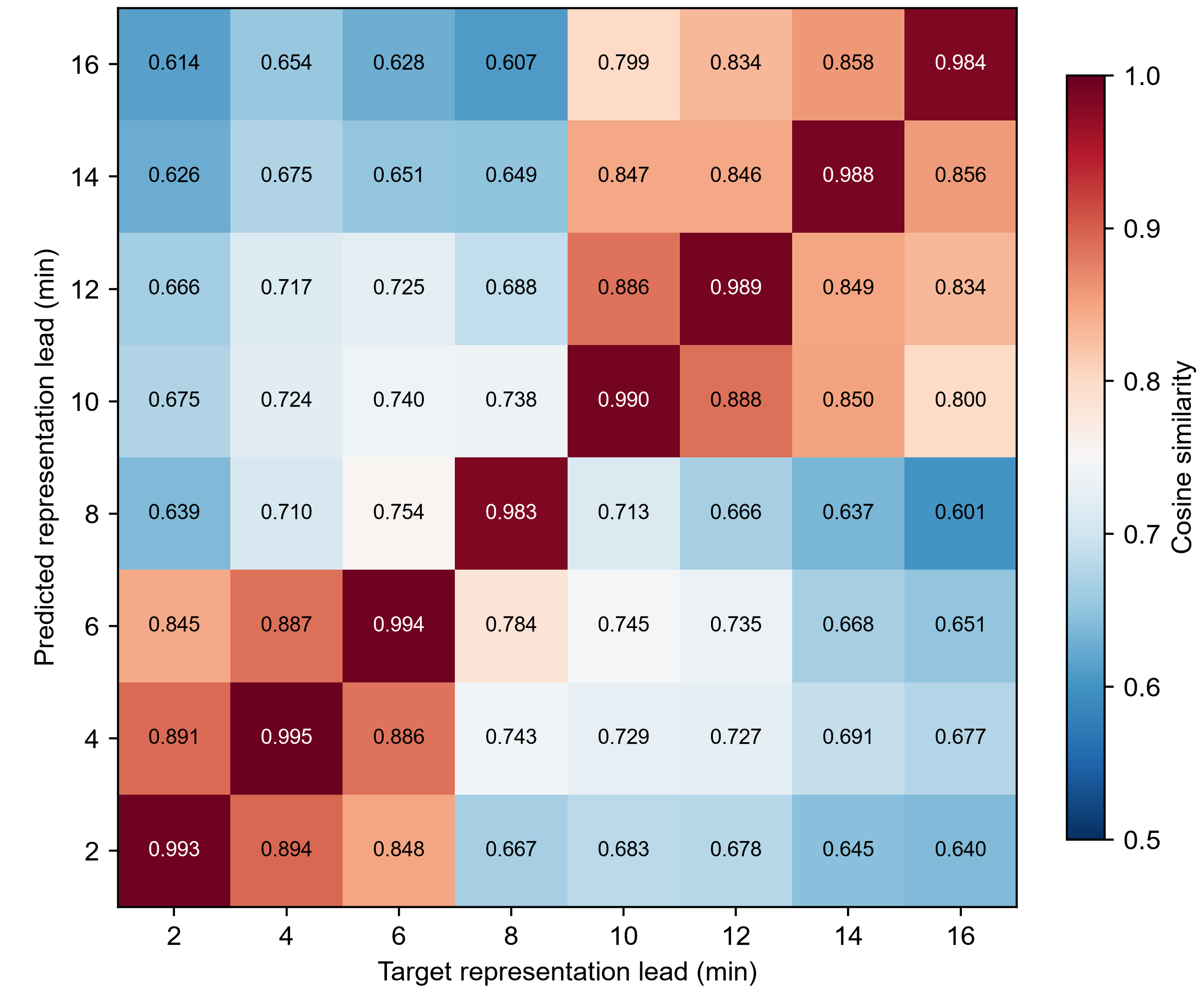}
  \caption{Cosine similarity of future representations on the validation set. Similarities between predicted and target representations are computed for each window and averaged; rows and columns indicate forecast and target horizons, respectively.}
  \label{fig:representation-diagnostics}
\end{figure}

To examine whether PV-JEPA learns to predict representations of masked inputs during pretraining, we use the checkpoint with the best validation performance and simultaneously mask future sky images and power in the $1069$ validation windows. The context encoder processes the historical observations, and the representation predictor estimates representations for the next $8$ time steps. The target encoder produces reference representations from the complete sequence, including true future observations. For each window, we calculate cosine similarities between representations at each predicted time and reference representations at each target time, then average across windows. Figure~\ref{fig:representation-diagnostics} shows the result.

The heatmap diagonal compares predicted and target representations at the same time step. Their mean cosine similarity ranges from $0.983$ to $0.995$, and each predicted representation is most similar to the target at its corresponding time step. This supports the ability of the pretrained model to predict masked future representations.

\subsubsection{Important regions in sky images}
To identify image regions associated with the model's power forecast, we apply integrated gradients (IG)~\citep{sundararajan2017axiomatic} to the historical sky images while keeping historical power fixed. The explained output is the mean of the model's median power forecasts over the next $8$ steps.
The reference image used as the IG baseline is constructed by replacing pixels within a disk of radius $30$ pixels centered on each image with the training-set channel means; pixels outside the disk retain their original values. IG is computed along the straight path from the reference image to the original input using Gauss--Legendre quadrature.

\begin{figure}[!htbp]
  \centering
  \includegraphics[width=\linewidth]{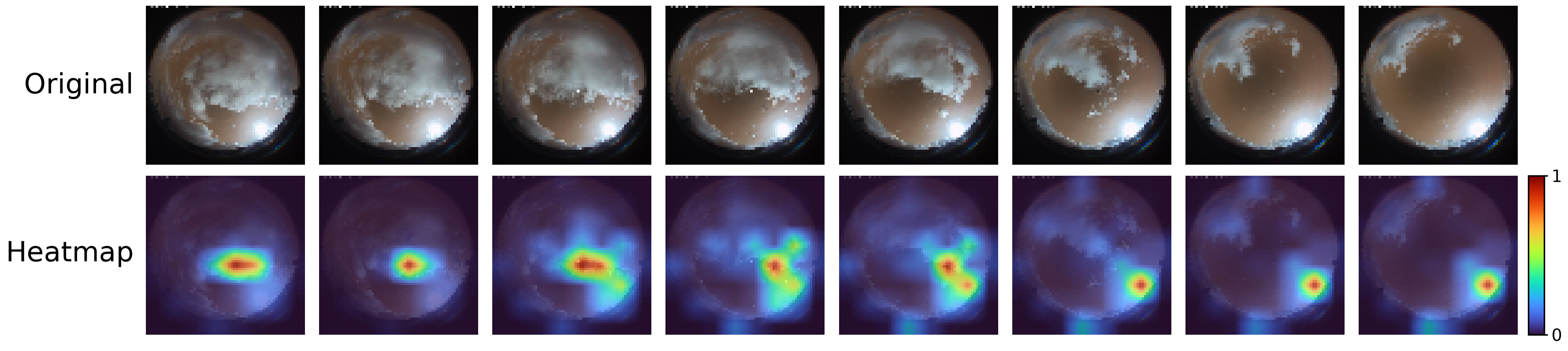}
  \caption{Visual attribution for a cloudy sequence. The top row shows original images and the bottom row attribution heatmaps; colors indicate relative attribution within each frame only.}
  \label{fig:visual-ig}
\end{figure}

Figure~\ref{fig:visual-ig} shows the $8$ historical frames of a cloudy sequence and their attribution maps. For each frame, absolute attributions are summed across channels and within $8\times8$-pixel blocks to form an $8\times8$ grid, which is then normalized by its own maximum. The maps are interpolated for display. Colors therefore indicate relative attribution within each frame and do not distinguish positive from negative contributions.
The high-attribution regions change across the sequence, appearing in cloud regions in earlier frames and closer to the bright solar region in later frames. Together with the spatial occlusion experiment, which measures changes in forecast error after regions are masked, these maps show which image regions are associated with the prediction for this example.

\subsection{Discussion}
\label{sec:discussion}
PV-JEPA achieves better overall test performance than the baseline models, with an $R^2$ of approximately $0.89$. Under the same test conditions, a previously developed directly supervised forecasting model retained a test $R^2$ near $0.89$ after adjustments to several network modules and loss functions. With predictive representation learning, overall accuracy is also at this level. Neither the different training paradigms nor the model adjustments substantially exceeded this range, suggesting that the influence of data distributions on forecasting should be examined alongside model design. To compare power changes within forecast windows in the training and test sets, we define cumulative power variation as
\begin{equation}
  V_t=\sum_{h=1}^{8}\left|P_{t+h}-P_{t+h-1}\right|,
  \label{eq:power-variation}
\end{equation}
where $P_t$ is measured power at the forecast origin and $P_{t+1},\ldots,P_{t+8}$ are measured power values over the next $16$~min at $2$~min resolution. $V_t$ sums the magnitudes of power changes between adjacent times to describe cumulative variation over the entire forecast window.

\begin{figure}[!htbp]
  \centering
  \includegraphics[width=\linewidth]{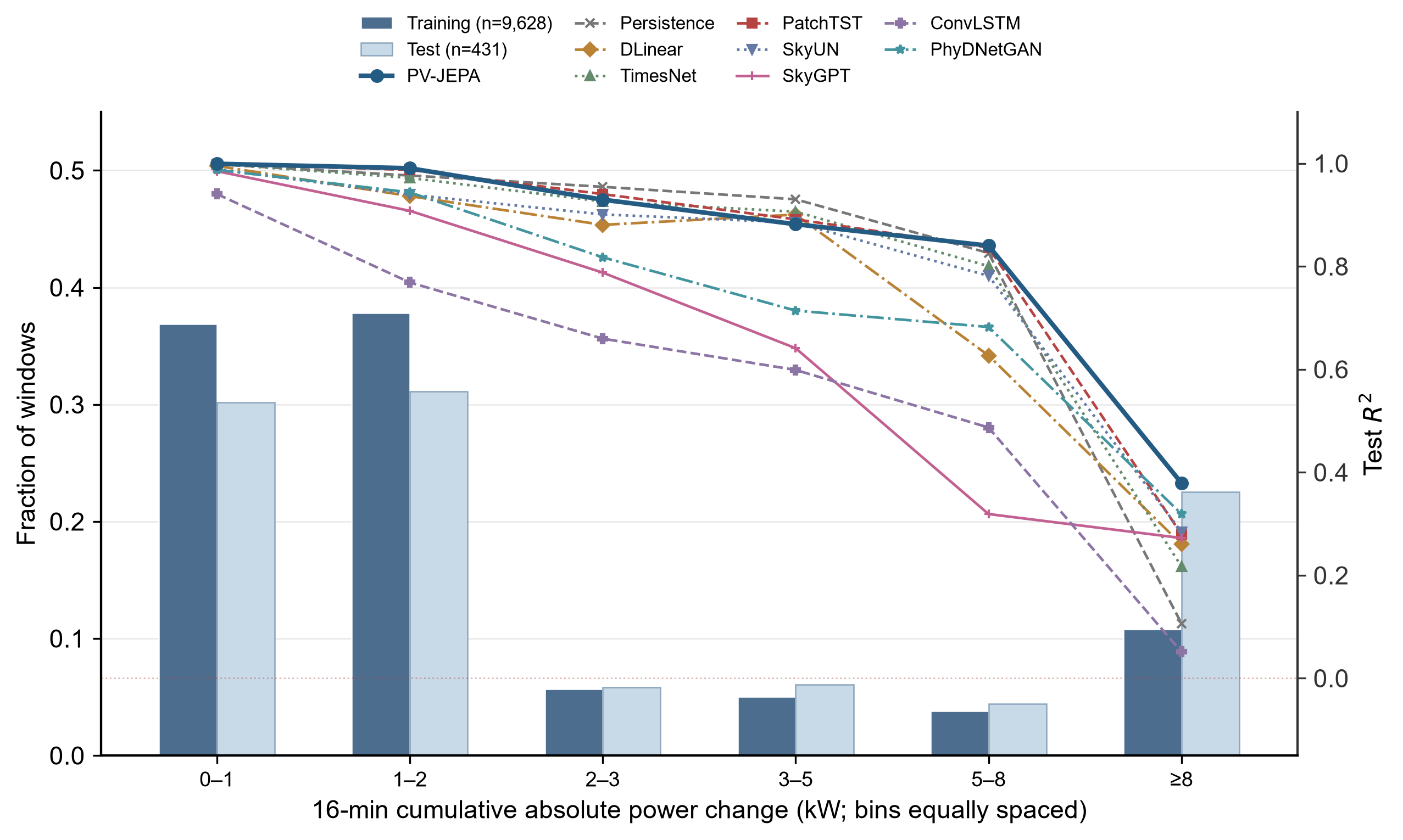}
  \caption{Cumulative power variation and forecasting performance by window. Bars show the proportions of training and test windows, and the line shows test $R^2$ over all eight steps in each bin.}
  \label{fig:change-distribution}
\end{figure}

The horizontal axis in Fig.~\ref{fig:change-distribution} groups windows by cumulative power variation over the next $16$~min; larger values indicate more pronounced cumulative changes within a window. The bars show that training windows are more concentrated in the low-variation range of $0$--$2$~kW. The proportions of the two test-set groups in this range are each approximately $6.7$ percentage points lower than in the training set. In the high-variation range of at least $8$~kW, the proportion of test windows is approximately $11.7$ percentage points higher. Thus, high-variation windows make up a larger share of the test-set distribution.

The $75$th percentiles further illustrate this difference: approximately three-quarters of training windows have cumulative variation below $2.02$~kW, while approximately one-quarter of test windows exceed $6.30$~kW. The test performance curve shows that PV-JEPA's within-group $R^2$ generally decreases as cumulative variation increases. For windows with at least $8$~kW variation, $R^2$ falls to $0.379$ and RMSE reaches $4.93$~kW. High-variation windows are therefore more challenging to forecast, and their greater share in the test set may limit overall accuracy.

\begin{figure}[!htbp]
  \centering
  \includegraphics[width=.85\linewidth]{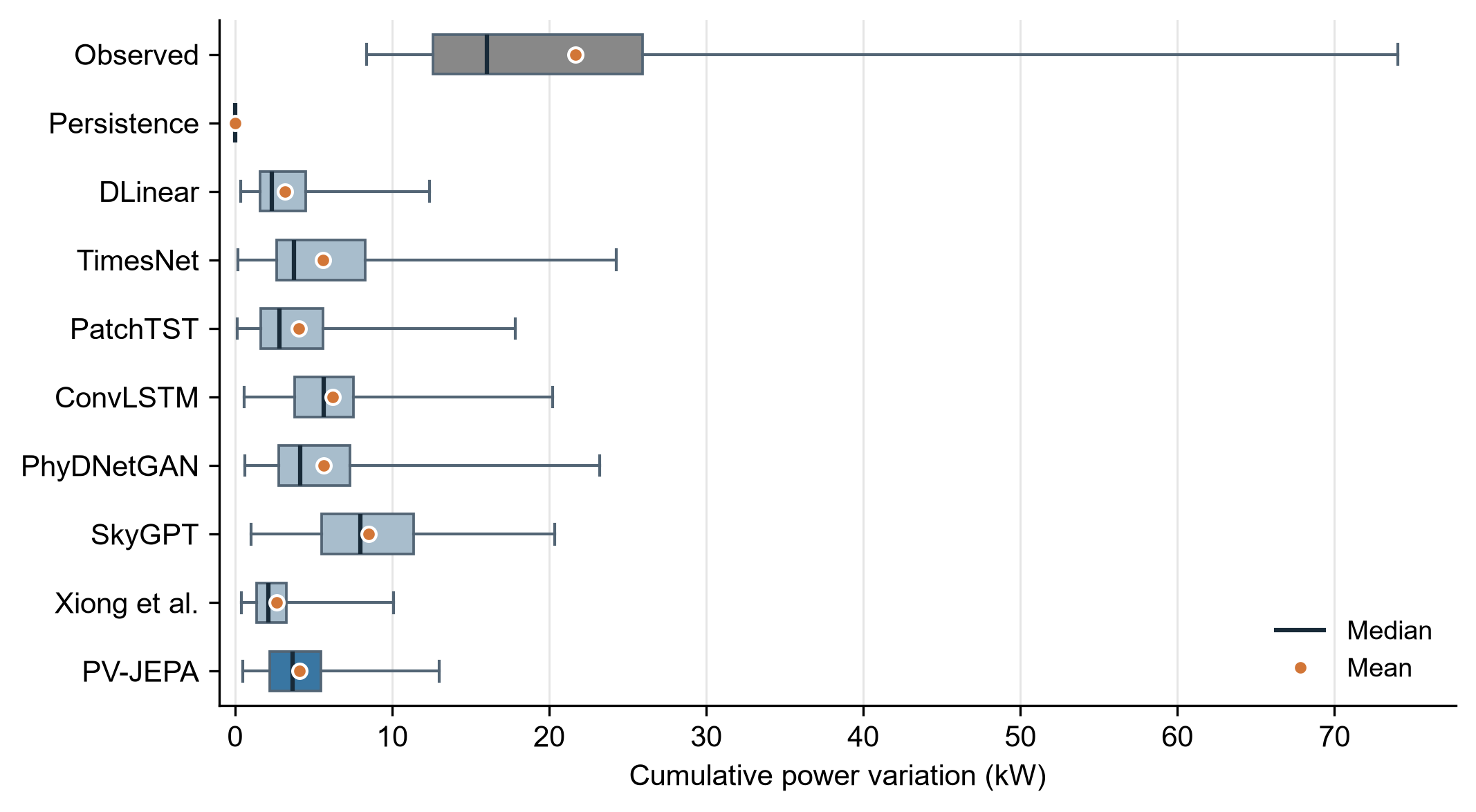}
  \caption{Distributions of cumulative power variation in high-variation test windows. Box ends indicate the $25$th and $75$th percentiles, the line in each box the median, dots the means, and whiskers the minimum and maximum. Windows are selected by observed cumulative variation of at least $8$~kW; each sequence is evaluated from measured power at the forecast origin to the eighth future forecast time.}
  \label{fig:variation-boxplot}
\end{figure}

Although the training set has more windows overall and still has more high-variation windows in absolute number than the test set, low-variation windows dominate its distribution. The model may therefore learn smooth changes more fully and fit the fewer large fluctuations less well. To compare responses to large fluctuations, Fig.~\ref{fig:variation-boxplot} shows distributions of cumulative variation in measured and predicted sequences for the $97$ test windows with observed cumulative variation of at least $8$~kW. Each is calculated from measured power at the forecast origin to the eighth future time.
The median observed cumulative variation is $16.03$~kW, whereas the median for every method is below $8$~kW. Mean variation is also lower for every method than for the observations, indicating generally smoother predicted waveforms in these high-variation windows. SkyGPT, ConvLSTM, and PhyDNetGAN have relatively larger mean variation, which may be related to forecasting power from generated future images without directly using historical power as input. The method of Xiong et al. also relies on future images but fuses historical power and has smaller mean variation. This difference suggests that including historical power may make forecasts smoother. Greater variation does not necessarily imply greater accuracy. This pattern is consistent with the dominance of low-variation training samples and suggests that adding high-variation samples or adjusting training sampling may improve forecasts in such scenarios.

Future work can incorporate large-fluctuation samples under different cloud conditions and further evaluate generalization across sites and weather conditions.

\section{Conclusion}
\label{sec:conclusion}

We propose PV-JEPA, a framework for ultra-short-term photovoltaic power forecasting that links sky images to future power through multimodal latent representation prediction, without first synthesizing future sky images.
CoMIX constructs cross-modal masked prediction tasks, while a slowly updated target branch supplies reference representations. HoCA combines image and power information through position-wise parallel cross-attention and feature-wise gating, allowing the predictor to learn representations at future positions.
In the downstream stage, the encoders and fusion module are frozen, while the predictor and prediction head are fine-tuned. A standard multi-quantile head outputs future power quantiles, with the median quantile providing the point forecast.

On the SKIPP'D cross-day test set, the multi-quantile head's median forecast achieves $R^2=0.8927$ and an RMSE of $2.4818$~kW. After monotonic rearrangement, the approximate CRPS on a common five-point quantile grid is $0.8887$~kW, and the nominal $80\%$ interval achieves coverage of $0.8144$.
In the representation reuse comparison, freezing the pretrained backbone and training only the prediction head, which accounts for approximately $0.7\%$ of total parameters, yields $R^2$ values of $0.8897$--$0.8909$ across three seeds.
After pretraining on paired data from the complete training segment, using $5\%$ of downstream supervised windows achieves accuracy close to that of an end-to-end baseline trained with all supervised windows.
These results support the reuse of predictive latent representations for power forecasting, reducing the need for full parameter updates and large numbers of supervised windows in same-site downstream learning.

This two-stage architecture connects predictive embeddings to power output without reconstructing future sky images.
It provides a basis for future research on latent-state learning across sites and data collection conditions.

\section*{Author contributions}
\textbf{Liang Pan} contributed to conceptualization and investigation and wrote the original draft.
\textbf{Xixi Sun} supervised the study and reviewed and edited the manuscript.

\section*{Data availability}
The SKIPP'D dataset used in this study is publicly available~\citep{nie2022skippd}.
The code developed for this study will be made available on GitHub upon acceptance of the manuscript.

\clearpage
\bibliographystyle{unsrtnat}
\bibliography{references}
\end{document}